\documentclass[10pt,twocolumn,letterpaper]{article}

 \usepackage{cvpr}              

\usepackage{comment}
\usepackage{bibunits} 
\usepackage{float}
\usepackage{graphicx}

\newcommand{\bx}{\mathbf{x}}

\newif\ifdraft
\draftfalse

\usepackage[table]{xcolor}
\definecolor{orange}{rgb}{1,0.5,0}

\ifdraft
  \newcommand{\CC}[1]{{\color{blue}{\bf CC: #1}}}
  \newcommand{\cc}[1]{{\color{blue} #1}}
  \newcommand{\RL}[1]{{\color{orange}{\bf RL: #1}}}
  \newcommand{\rl}[1]{{\color{orange} #1}}
\else
  \newcommand{\CC}[1]{}
  \newcommand{\cc}[1]{#1}
  \newcommand{\RL}[1]{}
  \newcommand{\rl}[1]{#1}
\fi

\definecolor{cvprblue}{rgb}{0.21,0.49,0.74}
\usepackage[pagebackref,breaklinks,colorlinks,allcolors=cvprblue]{hyperref}

\def\confName{CVPR}
\def\confYear{2027}

\title{BaReFit: Fast Garment Refitting via Body-Aware Transfer and Learned Refinement}

\author{%
    Cong Cao\textsuperscript{1}\hspace{0.75em}%
    Hao Li\textsuperscript{1}\hspace{0.75em}%
    Ren Li\textsuperscript{2}\thanks{Corresponding author.}\hspace{0.75em}\\%
    \textsuperscript{1}MBZUAI\qquad
    \textsuperscript{2}SUSTech\\
    {\ttfamily\small \{name.surname\}@mbzuai.ac.ae\qquad liren@sustech.edu.cn}
}

\makeatletter
\g@addto@macro\@maketitle{\begin{center}
  \begin{minipage}{\textwidth}
    \centering
    \includegraphics[width=0.95\linewidth]{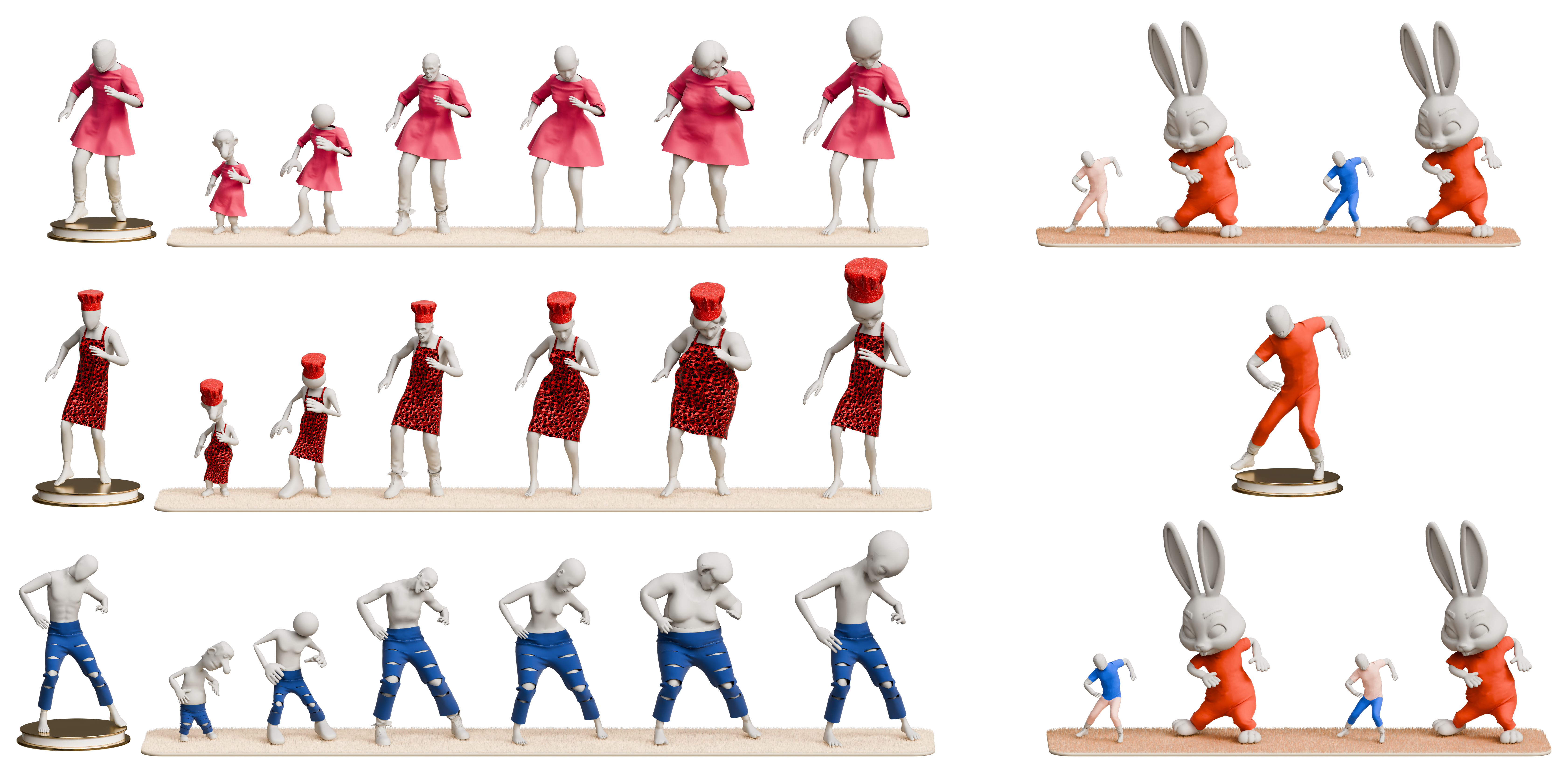}
    \captionof{figure}{\textbf{Garment refitting.}
    Our method refits a garment from a source character (on the stage) to target bodies in seconds.
    \emph{Left:} each row shows one garment refitted to target bodies whose proportions differ widely.
    \emph{Right:} the same bodysuit refitted to one target under different fit masks. Blue indicates regions constrained to preserve the original garment-to-body clearance, maintaining the source fit, while unmasked regions are free to retain the garment's original shape. }
    \label{fig:teaser}
  \end{minipage}
\end{center}
}
\makeatother

\begin{document}
\maketitle
\begin{abstract}

Garment refitting transfers an existing 3D garment from a source body to a target body, adapting its fit to the target shape and pose while preserving its original design and geometric details. Achieving efficient refitting across diverse garments and characters remains challenging, as existing methods often require costly per-instance optimization or rely on predefined garment templates and parametric human models. We introduce a two-stage garment refitting framework that couples a body-aware geometric initialization with a learned residual refiner. The body-aware initialization transfers the source garment to the target body using twist-aligned bone frames and body-fitted elliptical cylinders, accounting for skeletal variations and local body thickness. The refiner then predicts residual vertex displacements based on local garment geometry to resolve remaining interpenetrations and preserve fine-scale garment details. Together, these components enable high-quality refitting across diverse garments, body shapes, and poses with high efficiency. Furthermore, a user-controllable fit mask enables flexible, region-wise control over garment fit. Experiments demonstrate superior refitting quality compared to existing methods, while achieving an average speedup of $12.1\times$ over the best competing method.

\end{abstract}    
\section{Introduction}
\label{sec:intro}

3D garments are essential digital assets in a wide range of applications, including animation, video games, virtual try-on, and digital fashion. In these applications, a garment, initially designed or fitted for a particular character, often needs to be reused on characters with different body shapes and poses. Manually adapting the garment or recreating it for each new character is labor-intensive. Garment refitting aims to address this by transferring an existing garment from a source body to a target body, adapting its geometry to the target body shape while retaining the garment's original design. An effective refitting method needs to balance the objectives of body compatibility and garment fidelity. Specifically, the target body constrains where the garment should lie and how it should conform to the body, while the source garment provides constraints on how it should deform, including its original ease, silhouette, and local surface details. Achieving this balance across diverse garments, body shapes, and poses remains challenging.

Existing methods typically rely on per-instance optimization to adapt garments to target bodies. Some approaches~\cite{wang2018rule,chen2025dress} perform refitting through sewing-pattern adjustment guided by physics-based simulation. While effective in producing physically plausible results, they require access to the corresponding sewing patterns, which are often unavailable for existing 3D garment assets. Geometry-based methods overcome this limitation by directly deforming meshes. IFGR~\cite{huang2025ifgr}, for example, projects the target body onto its skeleton, maps it to the source skeleton, and then inflates the body while optimizing the garment geometry to preserve its original design and prevent intersections. However, its incorrect body-to-bone assignments can misplace the garment during inflation, compromising its robustness to pose variations. LoBoFit~\cite{zhang2026lobofit} improves pose robustness by initializing the garment through blended bone-local mappings and refining the result by jointly optimizing local-coordinate and blending-weight residuals. Despite these advances, the instance-specific iterative optimization of these methods makes the refitting process computationally expensive and could take minutes for a single garment-body pair. 

Neural-based methods, such as~\cite{guan2012drape,patel20tailornet,li2023isp,corona2021smplicit}, offer a more efficient alternative by learning garment deformation through data-driven models, enabling fast feed-forward inference without per-instance optimization. However, they typically rely on parametric human models like SMPL~\cite{loper2015smpl} or predefined garment templates. These dependencies limit their applicability to diverse character geometries and garment configurations, making them difficult to generalize to arbitrary garments, body shapes and poses.

\rl{To address these limitations, we propose a two-stage garment refitting framework that handles large-scale body adaptation through explicit geometric mappings and learns only the remaining local corrections. We first introduce a body-aware initialization that transfers the source garment to the target body using twist-aligned bone frames and local body-thickness adaptation, providing reliable placement while preserving the garment's overall design. A neural refiner then predicts residual deformations to resolve interpenetrations and recover fine details.
Since the initialization handles major shape changes and the refiner operates on local geometry, our approach generalizes across diverse character geometries and garment topologies. Moreover, the learned refinement eliminates costly per-instance optimization, enabling fast refitting.
We further introduce fit control through user-defined masks, allowing users to specify which garment vertices should fit closely to the body while preserving the original fit elsewhere. Together, these components enable efficient, high-fidelity refitting of arbitrary garments across diverse body shapes and poses, with flexible control over the resulting fit, as illustrated in Figure~\ref{fig:teaser}.}
Code and models will be released.

\section{Related Work}
\label{sec:related}
\paragraph{Optimization-based methods.}
These methods adapt garments to target bodies through per-instance solving, either via physics-based simulation or direct geometric deformation guided by designed optimization procedures.

\emph{Simulation-based methods.}
Simulation-based methods, e.g.,~\cite{bartle2016physics,li2024diffavatar,eggler2024digital}, typically modify a garment's rest configuration by optimizing its sewing-pattern parameters, and then rely on cloth-body interactions to obtain the final drape on the target body. ~\cite{wang2018rule} formulates sewing-pattern adjustment as an optimization problem guided by garment-fitting objectives. Dress Anyone~\cite{chen2025dress} combines geometric deformation with differentiable cloth simulation to adapt garments and their corresponding patterns to target bodies, while requiring consistent mesh connectivity between source and target bodies. To better regularize pattern geometry, ~\cite{cao2026learning} introduces a learned shape prior for pattern optimization through differentiable simulation. Despite their effectiveness, these approaches rely on sewing-pattern representations, which limits their applicability to existing garment meshes for which pattern information is unavailable. LUIVITON~\cite{cao2025learned} removes the need for explicit sewing patterns by estimating garment-body correspondences and driving a cloth simulator through a body proxy to transfer garments to diverse humanoid characters. However, it primarily focuses on simulation-driven garment transfer rather than refitting an existing posed garment while preserving its original fit and geometric details.

\emph{Geometry-based methods.}
Geometry-based methods directly deform garment meshes, avoiding the need for sewing patterns or full cloth simulation.~\cite{brouet2012design} formulates refitting through geometric constraints on design, proportionality and fit, but requires explicit correspondences between source and target bodies.~\cite{de2020garment} alternates mesh relaxation and rebinding to control geometric distortion and garment tightness, assuming matching body connectivity.~\cite{pons2017clothcap} extracts garments from scans and refits them to new body shapes by transferring clothing displacements relative to an underlying parametric body model. More recently,~\cite{naik2026dress} estimates dense garment-to-body correspondences using SMPL-based isomap embeddings for coarse refitting, followed by Laplacian detail transfer and per-instance physics-guided neural optimization. To reduce reliance on dense geometric correspondences, IFGR~\cite{huang2025ifgr} uses skeletal associations to initialize the garment through skeletal embedding, followed by body inflation with IPC-based collision handling~\cite{Li2020IPC}. However, its skeletal assignments and inflation strategy are sensitive to non-canonical poses. LoBoFit~\cite{zhang2026lobofit} blends mappings from multiple bones to maintain garment attachments across non-canonical poses. Its initialization uses the same bone-length ratio for all three local axes, leaving placement errors due to local body thickness or frame roll to be handled by per-instance optimization. Moreover, this per-instance iterative optimization is computationally expensive. In contrast, our method combines body-aware initialization with learned residual refinement, achieving accurate garment placement and efficient, high-fidelity refitting without per-instance optimization.

\paragraph{Learning-based methods.}
Learning-based methods predict garment deformation from body shape and pose, enabling fast feed-forward inference. Early approaches such as~\cite{guan2012drape,patel20tailornet} learn to drape garments onto different body configurations. However, they typically rely on predefined garment templates and parametric human models, limiting their applicability to arbitrary garment meshes and character geometries. To relax these constraints, subsequent methods explore more flexible garment representations.~\cite{bertiche2021deepsd} predicts skinning weights and blend shapes for garments with varying topologies, while~\cite{corona2021smplicit,li2022dig,de2023drapenet,li2023isp} employ implicit garment representations to encode garment for draping. \rl{However, they predict garment deformation from body shape and pose parameters, without explicitly modeling the geometric relationship between the garment and its source body. Consequently, preserving garment-specific fit and details across different body configurations remains challenging. 
In contrast, our method directly operates on input garment meshes without requiring predefined garment templates or a specific parametric human model. Its body-aware initialization adapts to diverse body geometries, while the connectivity-aware graph refiner handles varying garment meshes, enabling generalization across diverse garments and bodies.}
Another line of work~\cite{bertiche2021pbns,santesteban2022snug,grigorev2023hood,grigorev2024contourcraft} focuses on learning garment simulation and dynamics. These methods primarily focus on garment draping and dynamic simulation rather than refitting a garment from a source body to a target body.

\section{Method}
\label{sec:method}







\begin{figure*}[t]
    \centering
    \includegraphics[width=\textwidth]{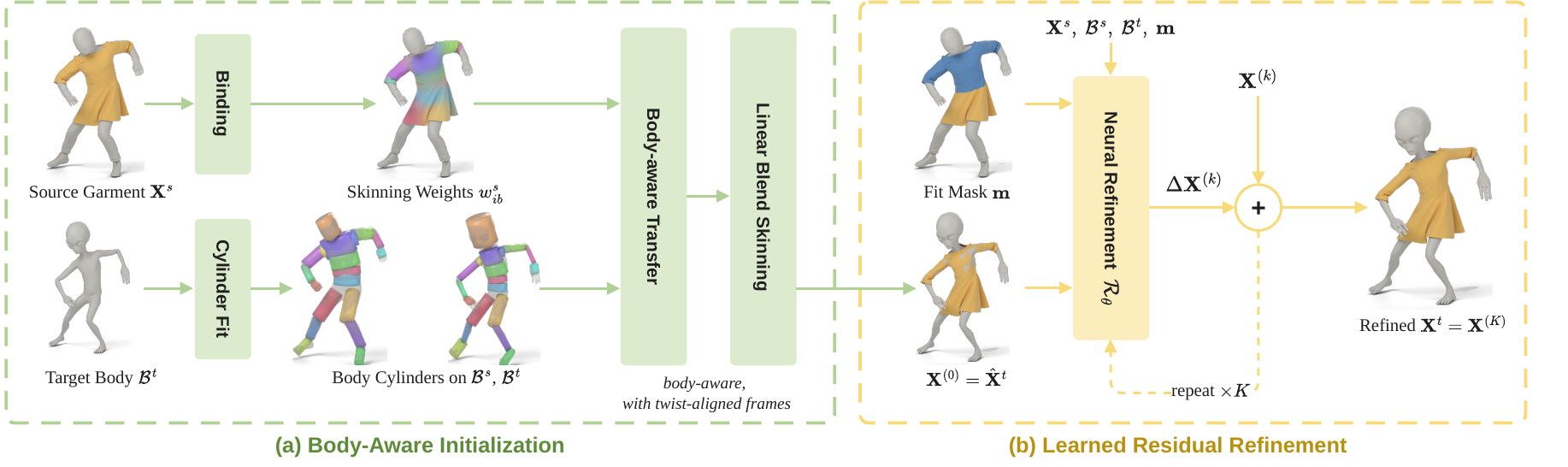}
    \caption{\textbf{Framework overview.}
    \rl{
    (a) Given a garment $\mathbf{X}^s$ draped on a source body $\mathcal{B}^s$ and a target body $\mathcal{B}^t$, our body-aware initialization adapts the garment to the target body shape, yielding an initial garment $\hat{\mathbf{X}}^t$.
    (b) The learned neural refiner $\mathcal{R}_\theta$ iteratively corrects residual deformations,
    while a user-specified fit mask $\mathbf{m}$ enables region-wise control over garment fit.
    }
    }
    \label{fig:pipeline}
\end{figure*}
\rl{Given a 3D garment mesh $\mathbf{X}^s$ fitted to a source body $\mathcal{B}^s$, our goal is to produce a refitted garment $\mathbf{X}^t$ that conforms to a target body $\mathcal{B}^t$ while preserving the source garment's design and geometric details. We assume both bodies are in a similar pose and are skinned to skeletons with corresponding bones. To this end, we introduce a garment-refitting framework as illustrated in Figure~\ref{fig:pipeline}. It consists of a body-aware initialization that establishes a geometrically informed garment placement by accounting for the target body's shape and volume, and a neural residual refiner that predicts the remaining local deformations to improve body conformity while preserving garment details and avoiding body-garment intersections. This combination enables our framework to efficiently adapt garments to target bodies while maintaining high fidelity to their original design.} 





\subsection{Body-Aware Initialization}
\label{sec:init}

Inspired by the bone-local mapping of~\cite{zhang2026lobofit}, our initialization is formulated as garment transfer using linear blend skinning (LBS), which blends transformations from multiple bones. However, the garment mapping of~\cite{zhang2026lobofit} primarily accounts for changes in skeletal proportions and orientations, and overlooks local body-thickness variations and roll discrepancies between corresponding source and target bone frames. This leads to inaccurate garment placement and local distortions, making it difficult for subsequent refinement to resolve. To address these issues, we \rl{introduce twist-aligned bone frames to prevent spurious rotations during garment transfer, and fit bone-associated elliptical cylinders to capture local body-thickness variations and guide the garment's transverse deformation.}

\rl{For each source garment vertex $\bx_i^s$, its initial target position is computed by blending the body-aware transferred coordinates associated with bone frames:
\begin{equation}\label{eq:blend}
\hat{\bx}_i^t := \sum_{b\in B} w_{ib}^s T_b(\bx_i^s),
\end{equation}
where $w_{ib}^s$ denotes the skinning weight of bone $b$ for vertex $\bx_i^s$, $T_b$ denotes the corresponding transfer operation, and $B$ is the set of bones in the skeleton.
$T_b$ maps $\bx^s$ from the source bone frame to the corresponding target bone frame while adapting its position to the target body's shape. The resulting bone-wise positions are then blended according to their skinning weights. We next detail the construction of the body-aware initialization.
}

\paragraph{Twist-aligned bone frames.}
\begin{figure}[t]
  \centering
  \includegraphics[width=\linewidth]{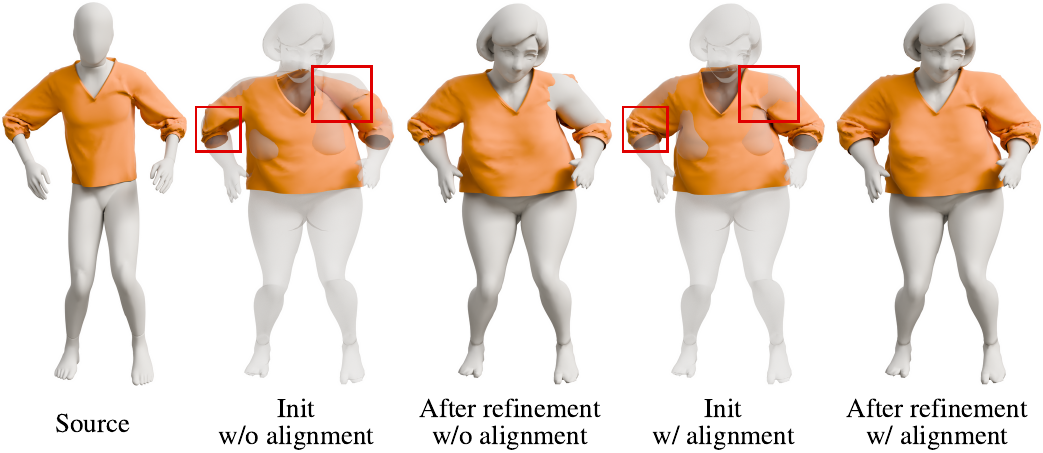}
  \caption{\rl{Comparison of garment refitting without (left) and with (right) twist-aligned bone frames. Twist alignment prevents spurious rotations during initialization, providing a more accurate garment placement that facilitates the recovery of the original design and geometric details during subsequent refinement.}
  }
  \label{fig:twist_result}
\end{figure}

\cc{
To transfer garment geometry across bodies, we follow \cite{zhang2026lobofit} to define a local orthonormal frame $[\mathbf{b}_x, \mathbf{b}_y, \mathbf{b}_z]$ for each bone $b$, centered at its origin $\mathbf{b}_o$. The longitudinal axis $\mathbf{b}_z$ follows the bone direction, while the transverse axis $\mathbf{b}_x$ is constructed recursively by projecting the parent's $\mathbf{b}_x$ onto the plane orthogonal to $\mathbf{b}_z$ and normalizing the result, starting from a pelvis frame defined by the hip joints.

Differences in body shape can shift joint positions and alter bone directions even under the same pose. When source and target bone frames are constructed independently, as in~\cite{zhang2026lobofit}, their transverse axes can become increasingly misaligned along skeletal chains, introducing unintended twists during garment transfer. To avoid this issue, we explicitly align their transverse orientations, while retaining the origin and the longitudinal axis of target bones. Specifically, we project the source transverse x-axis $\mathbf{b}_x^s$ onto the plane orthogonal to the target longitudinal axis $\mathbf{b}_z^t$ and normalize the result as
\begin{equation}
\begin{aligned}
\tilde{\mathbf{b}}_x^t
&= \mathbf{b}_x^s
- \left\langle \mathbf{b}_x^s, \mathbf{b}_z^t \right\rangle
  \mathbf{b}_z^t, \\
\mathbf{b}_x^t
&= \frac{\tilde{\mathbf{b}}_x^t}
        {\left\|\tilde{\mathbf{b}}_x^t\right\|},
\qquad
\mathbf{b}_y^t
= \mathbf{b}_z^t \times \mathbf{b}_x^t.
\end{aligned}
\label{eq:aligned-frame}
\end{equation}
This minimizes the angular deviation of the transverse axes subject to the target bone direction. As shown in Figure~\ref{fig:twist_result}, our aligned frames eliminate the sleeve twists introduced by the independently constructed bone frames of~\cite{zhang2026lobofit}, preserving the source garment's orientation around the arms.}

\paragraph{Body approximation.}
To account for local body-shape variations that cannot be captured by skeletal proportions alone, we approximate the body around each bone using an elliptical cylinder, as illustrated in Figure~\ref{fig:pipeline}(a).
For each bone $b$, we define the cylinder in its local frame $[\mathbf{b}_x,\mathbf{b}_y,\mathbf{b}_z]$ introduced above. A 3D point $\mathbf{p}$ can be represented by its axial coordinate $z$ and transverse coordinate $\mathbf{v}\in\mathbb{R}^2$ as
\begin{equation}
\label{eq:bone_frame_coor}
z = \langle \mathbf{p}-\mathbf{b}_o,\mathbf{b}_z\rangle,\
\mathbf{v} =
\begin{bmatrix}
\langle \mathbf{p}-\mathbf{b}_o,\mathbf{b}_x\rangle\\
\langle \mathbf{p}-\mathbf{b}_o,\mathbf{b}_y\rangle
\end{bmatrix}.
\end{equation}
The elliptical cylinder is defined independently of $z$ as
\begin{equation}
(\mathbf{v}-\mathbf{c_b})^\top
\mathbf{S_b}^{-1}
(\mathbf{v}-\mathbf{c}_b)=1,
\end{equation}
where $\mathbf{c}_b\in\mathbb{R}^2$ specifies the center of the cross-section, which can be offset from the bone axis, and the symmetric positive-definite matrix $\mathbf{S}_b$ describes the ellipse's shape and orientation.
We fit each ellipse to the largest connected region of body vertices that are predominantly skinned to $b$. The fitting minimizes a soft-$\ell_1$ loss on the normalized radial residuals. 
This process yields a pair of fitted cylinders $(\mathbf{c}_b^s,\mathbf{S}_b^s)$ and $(\mathbf{c}_b^t,\mathbf{S}_b^t)$, which characterize the local body thickness of the source and target bodies, respectively.

\rl{
\paragraph{Body-aware transfer.}

Given the fitted cylinders, we scale each vertex along the bone by the bone-length ratio and along its radial direction by the ratio of the fitted ellipse radii. For a source garment vertex $\mathbf{x}^s$ with bone-frame coordinates $(\mathbf{v},z)$ computed by Eq.~\ref{eq:bone_frame_coor}, we first compute its offset from the source cylinder center
\begin{equation}
\mathbf{q}=\mathbf{v}-\mathbf{c}_b^s
=r\mathbf{u},
\end{equation}
where $r=|\mathbf{q}|$ and $\mathbf{u}=\mathbf{q}/r$ is the radial direction.
We then compute the radii of the source and target ellipses along the same direction $\mathbf{u}$ by
\begin{equation}
\resizebox{0.43\textwidth}{!}{
$\begin{aligned}
R_b^s(\mathbf{u}) =
\left(\mathbf{u}^{\top}
(\mathbf{S}_b^s)^{-1}\mathbf{u}\right)^{-\frac{1}{2}},\
R_b^t(\mathbf{u}) =
\left(\mathbf{u}^{\top}
(\mathbf{S}_b^t)^{-1}\mathbf{u}\right)^{-\frac{1}{2}}.
\end{aligned}$
}
\end{equation}
The ratio between these radii defines a direction-dependent scaling factor
\begin{equation}
\alpha_b(\mathbf{u})=
\frac{R_b^t(\mathbf{u})}{R_b^s(\mathbf{u})},
\end{equation}
which is applied to the garment's radial offset as
\begin{equation}
\mathbf{q}'=\alpha_b(\mathbf{u})\mathbf{q}.
\end{equation}
Directional scaling adapts the garment to local body-shape changes.
The axial coordinate is scaled according to the ratio between the target and source bone lengths $L_b^s$ and $L_b^t$

\begin{equation}
z' = z\frac{L_b^t}{L_b^s}.
\label{eq:axial-scale}
\end{equation}
Finally, we can reconstruct the global position of the transferred garment vertex by
\begin{equation}
T_b(\bx^s)=\mathbf{b}_o^t+z'\mathbf{b}_z^t +
[\mathbf{b}_x^t,\mathbf{b}_y^t]
(\mathbf{c}_b^t+\mathbf{q}'),
\label{eq:transfer}
\end{equation}
which is the position transferred by bone $b$ and is blended across bones with the skinning weights in Eq.~\ref{eq:blend}.
}

\paragraph{Linear blend skinning.}
To compute the blending of Eq.~\ref{eq:blend}, we assign skinning weights to each garment vertex using the sampling-based diffusion strategy of~\cite{santesteban2021garmentcollisions}. We further smooth these weights in regions where neighboring body parts undergo substantially different scale changes between the source and target bodies. The first step alleviates artifacts caused by abrupt transitions in bone influences, while the second mitigates local stretching induced by inconsistent scaling across neighboring body parts. Together, these steps produce a smoother and more coherent garment initialization for subsequent refinement. More details can be found in Supplementary Materials.


\subsection{Neural Residual Refiner}
\label{sec:refiner}

While the body-aware initialization provides a geometrically informed starting point, residual body penetrations and local distortions still remain. To address these errors and recover fine-scale garment details of the original design, we introduce a neural residual refiner $\mathcal{R}_\theta$ that predicts per-vertex displacement corrections. The refiner operates in a small number of feed-forward passes, enabling efficient garment refinement without per-instance iterative optimization. Furthermore, we condition the refiner on a user-controllable fit mask, allowing users to flexibly adjust garment fit across different regions according to their preferences. 

\paragraph{Recurrent residual refinement.}
Our refiner $\mathcal{R}_\theta$ is a graph neural network with hierarchical message passing, following~\cite{grigorev2023hood}. Starting from the initialized garment $\hat{\mathbf{X}}^t$, we apply it iteratively to predict and correct the remaining geometric errors. Let $\mathbf{X}^{(k)}$ denote the garment after $k$ refinement passes:
\begin{equation}
\begin{aligned}
  \Delta\mathbf{X}^{(k)} &= \mathcal{R}_\theta(\mathbf{X}^{(k)};\mathbf{X}^s,\mathcal{B}^s,\mathcal{B}^t,\mathbf{m}),\\
  \mathbf{X}^{(k+1)} &= \mathbf{X}^{(k)} + \Delta\mathbf{X}^{(k)},
\end{aligned}
\label{eq:refiner}
\end{equation}
where $\Delta\mathbf{X}^{(k)}$ is the predicted per-vertex displacement and $\mathbf{m}$ is an optional user-provided fit mask, introduced below. We start from $\mathbf{X}^{(0)}=\hat{\mathbf{X}}^t$ and take $\mathbf{X}^t=\mathbf{X}^{(K)}$ after $K$ passes as the refitted garment. We train with $K=3$ and use $K=5$ at inference unless stated otherwise.

\paragraph{Graph representation and features.}
At each refinement pass, we construct a graph comprising garment vertices and target-body vertices, connected by garment mesh edges, coarse edges, and garment-body edges. The hierarchical message passing of~\cite{grigorev2023hood} is used to capture both local geometric interactions and long-range dependencies. Each node and edge type is encoded by a dedicated MLP, followed by a hierarchical message-passing processor and a vertex decoder.

The input features encode the current garment geometry, the original garment configuration, and their relationships to the body. For garment vertices, we use current positions, current and source vertex normals and uniform Laplacians, input garment-target body signed distance $d^t(\mathbf{x}_i^{(k)})$, and a fit-conditioning feature $f_i$ derived from the fitting mask $\mathbf{m}$. Garment mesh edges encode current and source edge vectors, dihedral-angle cosines, and boundary indicators, while coarse edges contain the corresponding edge vectors. 
Target-body vertices are represented by their surface normals. To capture garment-body interactions, each garment vertex is connected to its nearest target-body vertex within a radius $\rho$, using their relative offset as the edge feature. More details are in Supplementary Materials.


\begin{table*}[htbp]
\centering
\caption{\textbf{Quantitative comparison with LoBoFit~\cite{zhang2026lobofit}.} We evaluated all 1631 test samples.
The geometric losses 
($\mathcal{L}_{\text{col}}$, $\mathcal{L}_{\text{fit}}$, $\mathcal{L}_{\text{bend}}$, $\mathcal{L}_{\text{cur}}$, $\mathcal{L}_{\text{lap}}$, $\mathcal{L}_{\text{ax}}$)
and their sum (Total) are reported in units of $10^{-3}$. Our results are reported after 3 and 5 refinement passes. }
\label{tab:lobofit_comparison}
\normalsize
\setlength{\tabcolsep}{3.5pt}
\renewcommand{\arraystretch}{1.12}
\begin{tabular*}{\linewidth}{@{\extracolsep{\fill}}*{9}{c}@{}}
\toprule
 & $\mathcal{L}_{\text{col}}$ & $\mathcal{L}_{\text{fit}}$ & $\mathcal{L}_{\text{bend}}$ & $\mathcal{L}_{\text{cur}}$ & $\mathcal{L}_{\text{lap}}$ & $\mathcal{L}_{\text{ax}}$ & Total & Pen.\ area (cm$^2$) \\
\midrule
LoBoFit           & \textbf{0.221} & 2.52 & 3.44 & 0.314 & 4.23 & 2.69 & 13.41 & 11.07 \\
Ours (3 passes)   & 0.405 & 2.49 & 3.05 & 0.362 & 3.38 & \textbf{0.996} & 10.69 & 8.08 \\
Ours (5 passes)   & 0.335 & \textbf{2.26} & \textbf{2.95} & \textbf{0.292} & \textbf{3.27} & 1.18 & \textbf{10.28} & \textbf{5.71} \\
\bottomrule
\end{tabular*}
\end{table*}
\paragraph{Fit conditioning.}
To enable user control over garment fit, we introduce a binary mask $\mathbf{m}\in\{0,1\}^N$ over the $N$ garment vertices, where $m_i=1$ indicates that garment vertex $i$ should preserve its original clearance from the body. 
We encode this constraint as a per-vertex feature:

\cc{\begin{equation}
f_i =
\begin{cases}
d^t(\mathbf{x}_i^{(k)})-d^s(\mathbf{x}_i^s), & m_i=1,\\
\bar{f}, & m_i=0,
\end{cases}
\label{eq:fit-feature}
\end{equation}
where $d^s$ and $d^t$ denote signed distance functions to the source and target bodies, respectively. For masked vertices, $f_i$ measures the deviation from the original garment-body clearance, with negative and positive values indicating tighter and looser fits, respectively. Unmasked vertices take a constant $\bar{f}$ chosen outside the attainable range of clearance deviations, so that they remain distinguishable from masked vertices. We recompute $d^t$ for $f_i$ at each refinement pass so that the network progressively adjusts the selected regions toward their desired fit.}
\rl{Compared with directly conditioning on the binary mask $m_i$, $f_i$ provides explicit feedback on the direction and magnitude of fit errors, which we empirically find to enable more effective refinement.}

\paragraph{Training.}
We train the network using the following refitting objective:
\begin{equation}
\resizebox{0.42\textwidth}{!}{
  $\begin{aligned}
    \mathcal{L}_{\mathrm{E}}
    = \mathcal{L}_{\mathrm{col}}
     + \mathcal{L}_{\mathrm{fit}}
    +\mathcal{L}_{\mathrm{bend}}
     + \mathcal{L}_{\mathrm{cur}}
    +\mathcal{L}_{\mathrm{lap}}
     + \mathcal{L}_{\mathrm{ax}}.
  \end{aligned}$%
}
\label{eq:refitting-energy}
\end{equation}
The first five terms are the collision, fit, bending, curvature and Laplacian losses, as defined in~\cite{zhang2026lobofit}. The collision and fit losses penalize body penetrations and enforce the desired garment-body clearance in selected regions, while the bending, curvature and Laplacian losses preserve the source garment's folds, boundary curves and local geometric details. The axial loss $\mathcal{L}_{\mathrm{ax}}$ discourages garment sliding along the bones by penalizing axial displacement relative to the initialization:
\begin{equation}
\mathcal{L}_{\mathrm{ax}}=\frac{1}{N}\sum_{i=1}^{N}\sum_{b\in B}w_{ib}^s
\left(\frac{\langle\mathbf{x}_i^t-\hat{\mathbf{x}}_i^t,\mathbf{b}_z^t\rangle}{L_b^t}\right)^2,
\label{eq:axial-loss}
\end{equation}
where $\mathbf{x}_i^t$ and $\hat{\mathbf{x}}_i^t$ denote the refined and initialized vertex positions, and $w_{ib}^s$ the source skinning weight for bone $b$.
The inner product $\langle \cdot \rangle$ measures the displacement along each bone axis, normalized by its length, while the skinning weights emphasize the bones influencing each vertex.

\rl{
Although $\mathcal{L}_{\mathrm{E}}$ provides a self-supervised objective, optimizing it with randomly initialized network parameters is challenging due to competing geometric constraints.
We therefore adopt a three-stage training strategy to stabilize optimization. We first warm-start the network using the supervision loss $\mathcal{L}_{\mathrm{S}}=\|\mathbf{X}^t-\mathbf{X}^t_{\mathrm{gt}}\|^2_2$, on a set of supervised refitting examples, whose target garments are generated through per-instance optimization, as described in Sec.~\ref{sec:data}. We then introduce $\mathcal{L}_{\mathrm{E}}$ while retaining $\mathcal{L}_{\mathrm{S}}$, and finally remove $\mathcal{L}_{\mathrm{S}}$ and continue training solely with $\mathcal{L}_{\mathrm{E}}$. In this final stage, we replace the fixed training fit masks with randomly sampled unions of body regions, with each region selected independently with a probability of 50\%. Since $\mathcal{L}_{\mathrm{E}}$ requires no ground-truth refitting targets, this enables training with diverse fit masks without collecting corresponding supervision data, thereby improving generalization.
}

\section{Experiments}
\subsection{Dataset}\label{sec:data}
We use the body and garment meshes from~\cite{zhang2026lobofit}. For training, 6 garments are simulated on a mannequin source body undergoing a motion sequence in Marvelous Designer~\cite{marvelousdesigner}. \rl{We generate supervision targets using the optimization procedure of~\cite{zhang2026lobofit}. However, to avoid large garment placement errors caused by its initialization, which can lead to poor optimization results, we replace the original initialization with our body-aware initialization.}
This yields 1048 training pairs and 99 validation pairs.

Our test set contains unseen target bodies, garments and poses, with poses drawn from a different motion sequence. The 6 target bodies exhibit substantial differences in proportions, including elongated limbs, prominent bellies, broad torsos and stylized heads. The 8 garments comprise a dress, a hooded T-shirt, ruffle-hem pants, a bodysuit, bib shorts, a top, a short hoodie and a godet skirt. We simulate each garment on its source body along the test motion sequence and sample every fifth frame, yielding 1631 test samples.



\begin{figure*}[t]
    \centering
    \includegraphics[width=0.8\textwidth]{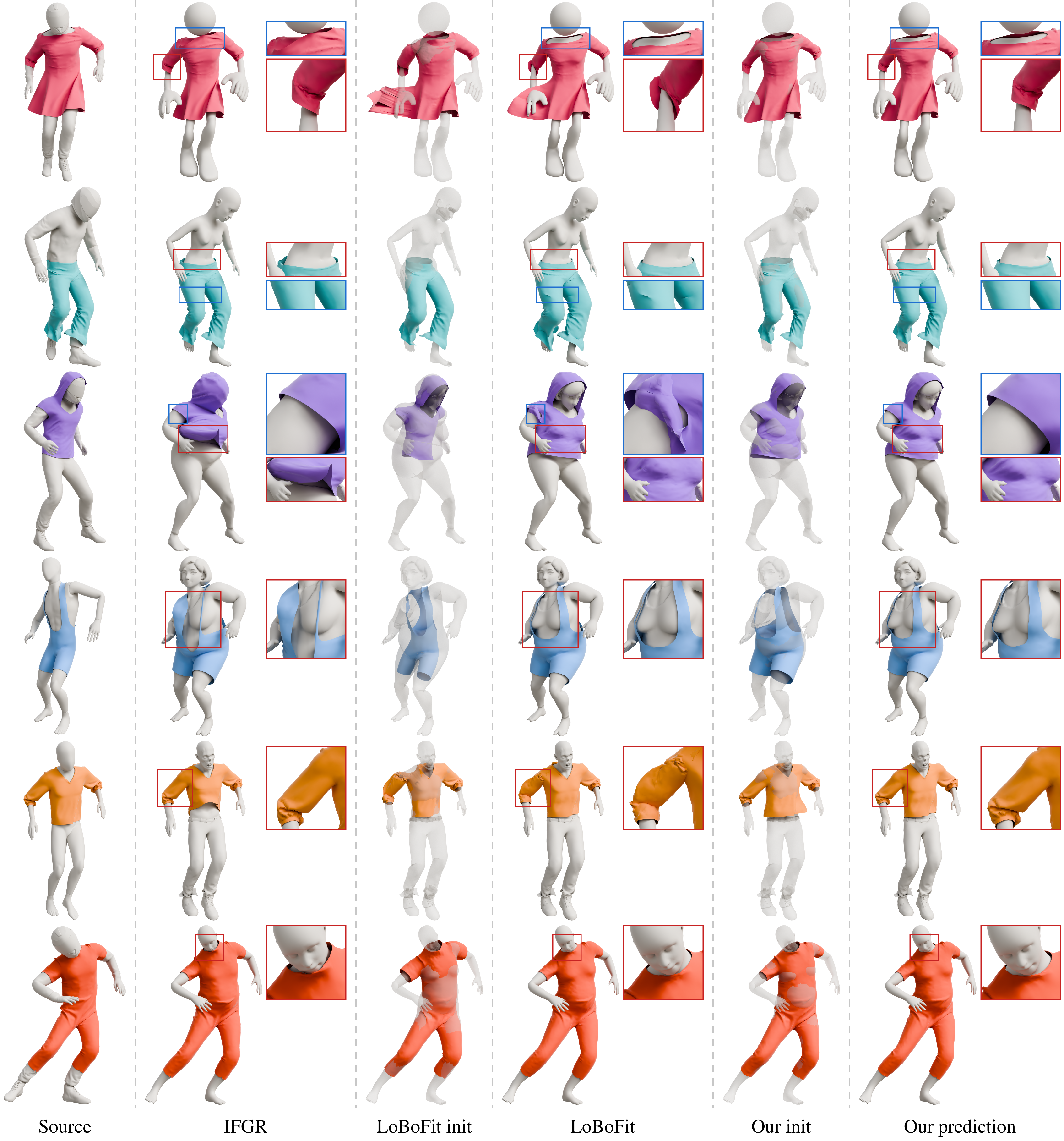}
    \caption{\textbf{Qualitative comparison with IFGR~\cite{huang2025ifgr} and LoBoFit~\cite{zhang2026lobofit}.} Each row shows a source garment (left) refitted to a target body with a different shape. Body heights are normalized for visual comparison. 
    }
    \label{fig:ifgr_lobofit_ours}
\end{figure*}

\subsection{Evaluation}
\begin{table}[t]
\centering
\caption{\textbf{Runtime comparison.} For each garment, we report the vertex count and the runtime (in seconds).
}
\label{tab:runtime}
\small
\setlength{\tabcolsep}{3.5pt}
\renewcommand{\arraystretch}{1.12}
\begin{tabular*}{\linewidth}{@{\extracolsep{\fill}}lrrrr@{}}
\toprule
Garment & Vertices & \multicolumn{3}{c@{}}{Runtime (s) $\downarrow$} \\
\cmidrule(l){3-5}
 & & \textbf{Ours} & LoBoFit & IFGR \\
\midrule
Bib Shorts & 2,233 & \textbf{3.55} & 79.34 & 62.67 \\
Top & 6,402 & \textbf{5.80} & 76.36 & 271.32 \\
Short Hoodie & 13,237 & \textbf{7.55} & 74.81 & 251.60 \\
Godet Skirt & 13,386 & \textbf{5.66} & 66.48 & $>300$ \\
Dress & 16,358 & \textbf{8.27} & 77.79 & $>300$ \\
Hooded T-shirt & 8,917 & \textbf{6.88} & 75.91 & 207.47 \\
Ruffle-Hem Pants & 11,138 & \textbf{5.76} & 70.96 & $>300$ \\
Bodysuit & 17,155 & \textbf{6.66} & 84.10 & $>300$ \\
\bottomrule
\end{tabular*}
\end{table}
\rl{
We compare our method with two state-of-the-art methods, IFGR~\cite{huang2025ifgr} and LoBoFit~\cite{zhang2026lobofit}. As shown in Figure~\ref{fig:ifgr_lobofit_ours}, our method produces visually plausible refittings that conform naturally to the target body while preserving the source garment's original design and fine geometric details, without noticeable body penetrations. In contrast, IFGR produces noticeable garment distortions and misplacements, particularly in non-canonical poses (rows~3--4), while LoBoFit exhibits incorrect garment placement and residual penetrations around the sleeves and torso (rows~1--3 and~5). IFGR's pose-sensitive skeletal assignments and body inflation can displace garment regions, whereas LoBoFit's bone-local mappings neglect body-thickness variations and introduce spurious rotations due to misaligned bone frames. Such initialization errors are difficult to correct through subsequent optimization. By accounting for local body shape and aligning bone frames, our initialization places the garment closer to its desired configuration, allowing the learned refiner to focus on the remaining local corrections.

Table~\ref{tab:lobofit_comparison} presents the quantitative comparison with LoBoFit~\cite{zhang2026lobofit}. We exclude IFGR~\cite{huang2025ifgr} as its body inflation often stalls on imperfect source garments, preventing reliable quantitative evaluation. We report the geometric losses ($\mathcal{L}_{\text{col}}$, $\mathcal{L}_{\text{fit}}$, $\mathcal{L}_{\text{bend}}$, $\mathcal{L}_{\text{cur}}$, $\mathcal{L}_{\text{lap}}$, $\mathcal{L}_{\text{ax}}$), their sum (Total), and the penetration area (Pen. area), which measures the garment surface area inside the target body. Since the collision loss $\mathcal{L}_{\text{col}}$ also penalizes vertices within a margin of the body surface even without penetration, penetration area provides a more accurate measure of actual interpenetration. With only 3 refinement passes, our method achieves lower values on most of the geometric losses, along with lower total loss and penetration area than LoBoFit. Increasing to 5 passes adds only $0.2$ seconds while reducing the total loss from 10.69 to 10.28 and the penetration area from 8.08 to 5.71, demonstrating improved quality with additional refinement.
}

\paragraph{Runtime.}
As shown in Table~\ref{tab:runtime}, our method (5 passes) takes an average of $6.27$\,s per garment ($3.22$\,s for initialization and $3.05$\,s for refinement), achieving a $12.1\times$ speedup over LoBoFit ($75.72$\,s). In comparison, IFGR typically requires over $200$ seconds per garment.

\paragraph{Cycle consistency.}
\begin{figure}[t]
  \centering
  \includegraphics[width=\linewidth]{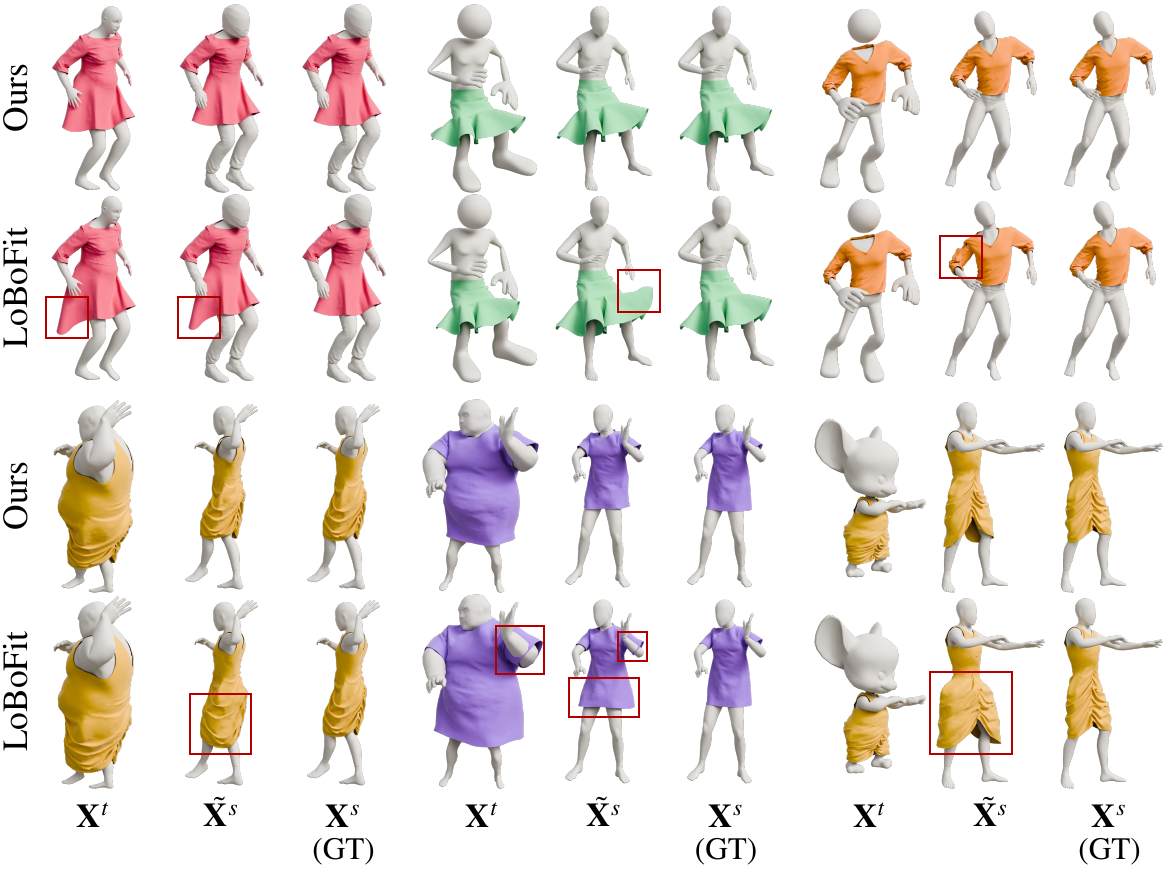}
  \caption{\textbf{Cycle consistency.} Each example refits the source garment $\mathbf{X}^s$ to a target avatar ($\mathbf{X}^t$) and back to the source avatar ($\tilde{\mathbf{X}}^s$). Compared to LoBoFit, our method preserves both the overall garment shape and the local details. 
}
  \label{fig:cycle}
\end{figure}

We evaluate design preservation through cycle refitting, $\mathbf{X}^s \rightarrow \mathbf{X}^t \rightarrow \tilde{\mathbf{X}}^s$, where the reconstructed garment $\tilde{\mathbf{X}}^s$ should match the original $\mathbf{X}^s$. Across 100 test cases, our method reduces the mean per-vertex cycle error by 30.3$\%$ compared with LoBoFit (9.71\,mm vs.\ 13.94\,mm).
Figure~\ref{fig:cycle} shows the qualitative comparison. LoBoFit exhibits noticeable sliding along the limbs, altering garment placement relative to the body, which is consistent with its higher axial loss $\mathcal{L}_{\text{ax}}$ in Table~\ref{tab:lobofit_comparison}. Moreover, it can produce distortions, such as the green skirt hem being pulled toward the hand, as well as body penetrations when refitting across substantial body-shape differences. In contrast, our method is more robust to these issues, better preserving the original garment placement, drape and wrinkles across the forward and reverse refitting processes.


\paragraph{Fit mask control.}
\begin{figure}[t]
  \centering
  \includegraphics[width=0.9\columnwidth]{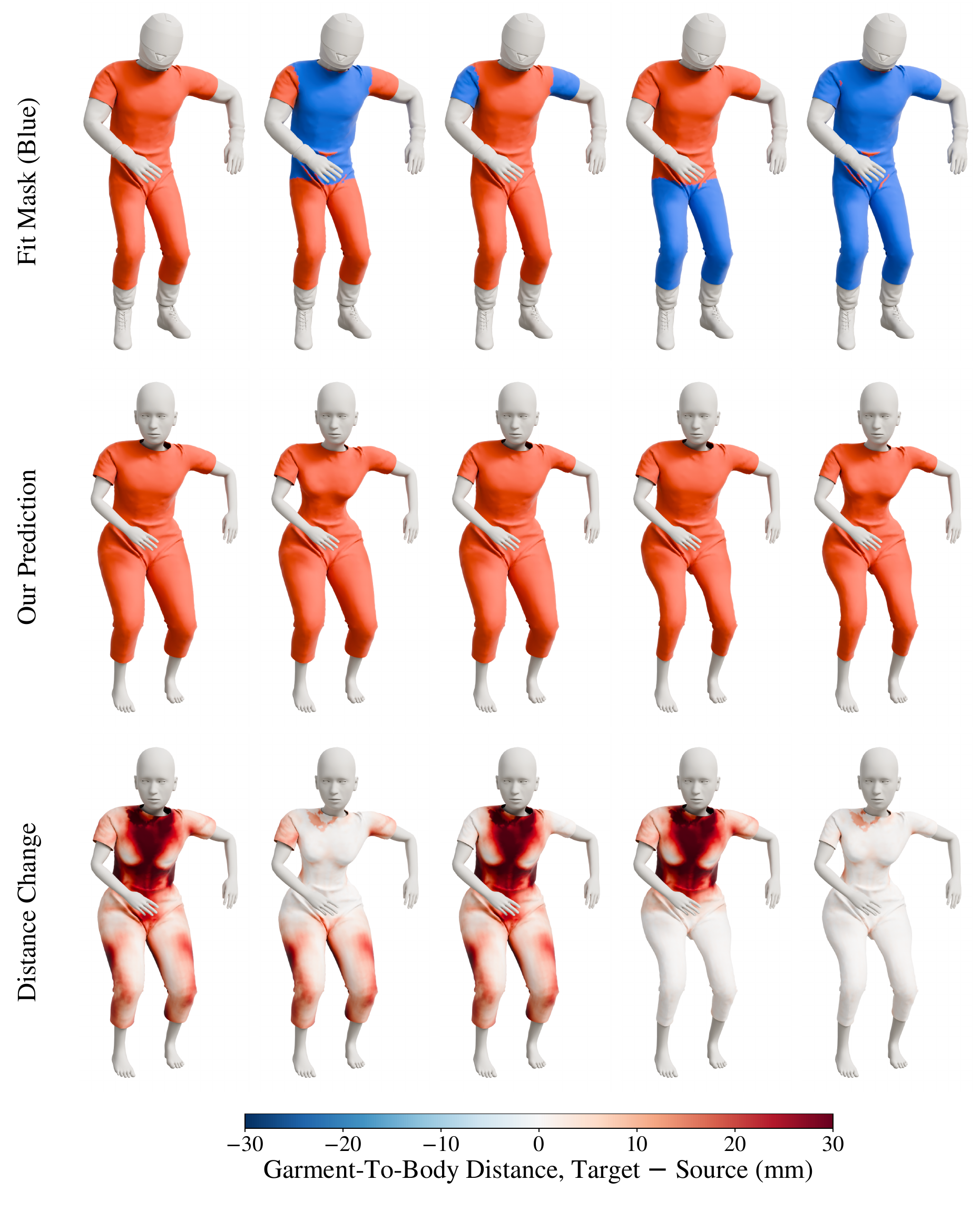}
  \caption{\textbf{Fit-mask control.} 
  The source garment is refitted to the same target body (middle row) under different fit masks (top row), with blue indicating regions constrained to preserve their original garment-to-body distance. The bottom row visualizes the change in garment-to-body distance relative to the source (target minus source), where values near zero indicate preservation of the original fit.
  }
  \label{fig:fitmask}
\end{figure}
Figure~\ref{fig:fitmask} demonstrates the effect of different fit masks (blue) during inference. The masked regions are encouraged to match their source garment-to-body clearance, preserving the original fit locally. The distance-change maps show how closely each result matches that clearance. In contrast, unmasked regions are free from this constraint, and the geometric losses guide shape and surface detail. This allows users to selectively control which regions preserve the source fit.
\section{Conclusion}

We presented an efficient and generalizable framework for refitting garments across diverse body shapes and poses. Our key idea is to separate large-scale body adaptation from local geometric refinement. By combining twist-aligned bone frames and local body-thickness adaptation, our body-aware initialization places garments close to their final configurations, allowing a learned refiner to focus on resolving residual penetrations and preserving garment details. This design avoids costly per-instance optimization while maintaining high geometric fidelity. Experiments demonstrate improved quality and robust generalization to unseen garments and bodies, with significantly reduced runtime. Furthermore, region-wise fit conditioning enables control over garment fit, allowing flexible customization.


\section*{LLM Usage Statement}
We used Claude (Anthropic) and ChatGPT (OpenAI) to edit and restructure the text, refine the related-work discussion and citations, assist with implementation and evaluation scripts, improve the writing, and check the manuscript for clarity and consistency. The authors take full responsibility for all submitted content.
{
    \small
    \bibliographystyle{ieeenat_fullname}
    \bibliography{main}

\begin{thebibliography}{7}
\providecommand{\natexlab}[1]{#1}
\providecommand{\url}[1]{\texttt{#1}}
\expandafter\ifx\csname urlstyle\endcsname\relax
  \providecommand{\doi}[1]{doi: #1}\else
  \providecommand{\doi}{doi: \begingroup \urlstyle{rm}\Url}\fi

\bibitem[{Adobe}()]{mixamo}
{Adobe}.
\newblock {Mixamo}.
\newblock \url{https://www.mixamo.com/}.

\bibitem[{Dawson-Haggerty et al.}()]{trimesh}
{Dawson-Haggerty et al.}
\newblock trimesh.
\newblock \url{https://trimesh.org/}.

\bibitem[Grigorev et~al.(2023)Grigorev, Black, and Hilliges]{grigorev2023hood}
Artur Grigorev, Michael~J Black, and Otmar Hilliges.
\newblock Hood: Hierarchical graphs for generalized modelling of clothing dynamics.
\newblock In \emph{Proceedings of the IEEE/CVF Conference on Computer Vision and Pattern Recognition}, pages 16965--16974, 2023.

\bibitem[Huang et~al.(2025)Huang, Ara{\'u}jo, Kunz, Zorin, Panozzo, and Zordan]{huang2025ifgr}
Zizhou Huang, Chrystiano Ara{\'u}jo, Andrew Kunz, Denis Zorin, Daniele Panozzo, and Victor Zordan.
\newblock Intersection-free garment retargeting.
\newblock In \emph{Proceedings of the Special Interest Group on Computer Graphics and Interactive Techniques Conference Conference Papers}, New York, NY, USA, 2025. Association for Computing Machinery.

\bibitem[Santesteban et~al.(2021)Santesteban, Thuerey, Otaduy, and Casas]{santesteban2021garmentcollisions}
Igor Santesteban, Nils Thuerey, Miguel~A Otaduy, and Dan Casas.
\newblock {Self-Supervised Collision Handling via Generative 3D Garment Models for Virtual Try-On}.
\newblock \emph{IEEE/CVF Conference on Computer Vision and Pattern Recognition (CVPR)}, 2021.

\bibitem[{Tencent Hunyuan3D Team}(2025)]{hunyuan3d2025hunyuan3d}
{Tencent Hunyuan3D Team}.
\newblock Hunyuan3d 2.1: From images to high-fidelity 3d assets with production-ready pbr material, 2025.

\bibitem[Zhang et~al.(2026)Zhang, Xin, Guo, Kang, Chu, and Hu]{zhang2026lobofit}
Meng Zhang, Yu Xin, Feiya Guo, Kaizhang Kang, Mengyu Chu, and Ruizhen Hu.
\newblock Lobofit: Flexible garment refitting via local bone mapping blending.
\newblock In \emph{Proceedings of the Special Interest Group on Computer Graphics and Interactive Techniques Conference Conference Papers}. Association for Computing Machinery, 2026.

\end{thebibliography}


\begin{thebibliography}{28}
\providecommand{\natexlab}[1]{#1}
\providecommand{\url}[1]{\texttt{#1}}
\expandafter\ifx\csname urlstyle\endcsname\relax
  \providecommand{\doi}[1]{doi: #1}\else
  \providecommand{\doi}{doi: \begingroup \urlstyle{rm}\Url}\fi

\bibitem[Bartle et~al.(2016)Bartle, Sheffer, Kim, Kaufman, Vining, and Berthouzoz]{bartle2016physics}
Aric Bartle, Alla Sheffer, Vladimir~G Kim, Danny~M Kaufman, Nicholas Vining, and Floraine Berthouzoz.
\newblock Physics-driven pattern adjustment for direct 3d garment editing.
\newblock \emph{ACM Trans. Graph.}, 35\penalty0 (4):\penalty0 50--1, 2016.

\bibitem[Bertiche et~al.(2021{\natexlab{a}})Bertiche, Madadi, and Escalera]{bertiche2021pbns}
Hugo Bertiche, Meysam Madadi, and Sergio Escalera.
\newblock Pbns: Physically based neural simulation for unsupervised garment pose space deformation.
\newblock \emph{ACM Trans. Graph.}, 40\penalty0 (6), 2021{\natexlab{a}}.

\bibitem[Bertiche et~al.(2021{\natexlab{b}})Bertiche, Madadi, Tylson, and Escalera]{bertiche2021deepsd}
Hugo Bertiche, Meysam Madadi, Emilio Tylson, and Sergio Escalera.
\newblock Deepsd: Automatic deep skinning and pose space deformation for 3d garment animation.
\newblock In \emph{Proceedings of the IEEE/CVF International Conference on Computer Vision}, pages 5471--5480, 2021{\natexlab{b}}.

\bibitem[Brouet et~al.(2012)Brouet, Sheffer, Boissieux, and Cani]{brouet2012design}
Remi Brouet, Alla Sheffer, Laurence Boissieux, and Marie-Paule Cani.
\newblock Design preserving garment transfer.
\newblock \emph{ACM Transactions on Graphics}, 31\penalty0 (4), 2012.

\bibitem[Cao et~al.(2026{\natexlab{a}})Cao, Cheng, Liu, Zheng, Lin, Li, Chkir, and Li]{cao2025learned}
Cong Cao, Xianhang Cheng, Jingyuan Liu, Yujian Zheng, Zhenhui Lin, Ren Li, Meriem Chkir, and Hao Li.
\newblock Learned universal interoperable virtual try-on.
\newblock \emph{ACM Trans. Graph.}, 45\penalty0 (4), 2026{\natexlab{a}}.

\bibitem[Cao et~al.(2026{\natexlab{b}})Cao, Li, Dumery, and Li]{cao2026learning}
Cong Cao, Ren Li, Corentin Dumery, and Hao Li.
\newblock Learning sewing patterns via latent flow matching of implicit fields.
\newblock In \emph{Proceedings of the Special Interest Group on Computer Graphics and Interactive Techniques Conference Conference Papers}. Association for Computing Machinery, 2026{\natexlab{b}}.

\bibitem[Chen et~al.(2025)Chen, Larionov, Kavan, Lin, Roble, Sorkine-Hornung, and Stuyck]{chen2025dress}
Hsiao-yu Chen, Egor Larionov, Ladislav Kavan, Gene Lin, Doug Roble, Olga Sorkine-Hornung, and Tuur Stuyck.
\newblock Dress anyone: Automatic physically-based garment pattern refitting.
\newblock \emph{Proceedings of the ACM on Computer Graphics and Interactive Techniques}, 8\penalty0 (4):\penalty0 1--17, 2025.

\bibitem[{CLO Virtual Fashion}()]{marvelousdesigner}
{CLO Virtual Fashion}.
\newblock {Marvelous Designer}.
\newblock \url{https://www.marvelousdesigner.com/}.

\bibitem[Corona et~al.(2021)Corona, Pumarola, Alenya, Pons-Moll, and Moreno-Noguer]{corona2021smplicit}
Enric Corona, Albert Pumarola, Guillem Alenya, Gerard Pons-Moll, and Francesc Moreno-Noguer.
\newblock Smplicit: Topology-aware generative model for clothed people.
\newblock In \emph{2021 IEEE/CVF conference on computer vision and pattern recognition (CVPR)}, pages 11870--11880. IEEE, 2021.

\bibitem[de~Goes et~al.(2020)de~Goes, Fong, and O'Malley]{de2020garment}
Fernando de Goes, Donald Fong, and Meredith O'Malley.
\newblock Garment refitting for digital characters.
\newblock In \emph{Special Interest Group on Computer Graphics and Interactive Techniques Conference Talks}, pages 1--2, 2020.

\bibitem[De~Luigi et~al.(2023)De~Luigi, Li, Guillard, Salzmann, and Fua]{de2023drapenet}
Luca De~Luigi, Ren Li, Benoit Guillard, Mathieu Salzmann, and Pascal Fua.
\newblock Drapenet: Garment generation and self-supervised draping.
\newblock In \emph{2023 IEEE/CVF conference on computer vision and pattern recognition (CVPR)}, pages 1451--1460. IEEE, 2023.

\bibitem[Eggler et~al.(2024)Eggler, Falque, Liu, Vidal-Calleja, Sorkine-Hornung, and Pietroni]{eggler2024digital}
Anna~Maria Eggler, Raphael Falque, Mark Liu, Teresa Vidal-Calleja, Olga Sorkine-Hornung, and Nico Pietroni.
\newblock Digital garment alteration.
\newblock \emph{Computer Graphics Forum}, 43\penalty0 (7):\penalty0 e15248, 2024.

\bibitem[Grigorev et~al.(2023)Grigorev, Black, and Hilliges]{grigorev2023hood}
Artur Grigorev, Michael~J Black, and Otmar Hilliges.
\newblock Hood: Hierarchical graphs for generalized modelling of clothing dynamics.
\newblock In \emph{Proceedings of the IEEE/CVF Conference on Computer Vision and Pattern Recognition}, pages 16965--16974, 2023.

\bibitem[Grigorev et~al.(2024)Grigorev, Becherini, Black, Hilliges, and Thomaszewski]{grigorev2024contourcraft}
Artur Grigorev, Giorgio Becherini, Michael Black, Otmar Hilliges, and Bernhard Thomaszewski.
\newblock {ContourCraft}: Learning to resolve intersections in neural multi-garment simulations.
\newblock In \emph{ACM SIGGRAPH 2024 Conference Papers}, pages 1--10, 2024.

\bibitem[Guan et~al.(2012)Guan, Reiss, Hirshberg, Weiss, and Black]{guan2012drape}
Peng Guan, Loretta Reiss, David~A Hirshberg, Alexander Weiss, and Michael~J Black.
\newblock Drape: Dressing any person.
\newblock \emph{ACM Transactions on Graphics (ToG)}, 31\penalty0 (4):\penalty0 1--10, 2012.

\bibitem[Huang et~al.(2025)Huang, Ara{\'u}jo, Kunz, Zorin, Panozzo, and Zordan]{huang2025ifgr}
Zizhou Huang, Chrystiano Ara{\'u}jo, Andrew Kunz, Denis Zorin, Daniele Panozzo, and Victor Zordan.
\newblock Intersection-free garment retargeting.
\newblock In \emph{Proceedings of the Special Interest Group on Computer Graphics and Interactive Techniques Conference Conference Papers}, New York, NY, USA, 2025. Association for Computing Machinery.

\bibitem[Li et~al.(2020)Li, Ferguson, Schneider, Langlois, Zorin, Panozzo, Jiang, and Kaufman]{Li2020IPC}
Minchen Li, Zachary Ferguson, Teseo Schneider, Timothy Langlois, Denis Zorin, Daniele Panozzo, Chenfanfu Jiang, and Danny~M. Kaufman.
\newblock Incremental potential contact: Intersection- and inversion-free large deformation dynamics.
\newblock \emph{{ACM} Trans. Graph. (SIGGRAPH)}, 39\penalty0 (4), 2020.

\bibitem[Li et~al.(2022)Li, Guillard, Remelli, and Fua]{li2022dig}
Ren Li, Benoit Guillard, Edoardo Remelli, and Pascal Fua.
\newblock Dig: Draping implicit garment over the human body.
\newblock In \emph{Asian Conference on Computer Vision}, pages 344--359. Springer, 2022.

\bibitem[Li et~al.(2023)Li, Guillard, and Fua]{li2023isp}
Ren Li, Beno{\^\i}t Guillard, and Pascal Fua.
\newblock Isp: Multi-layered garment draping with implicit sewing patterns.
\newblock \emph{Advances in Neural Information Processing Systems}, 36:\penalty0 40294--40319, 2023.

\bibitem[Li et~al.(2024)Li, Chen, Larionov, Sarafianos, Matusik, and Stuyck]{li2024diffavatar}
Yifei Li, Hsiao-yu Chen, Egor Larionov, Nikolaos Sarafianos, Wojciech Matusik, and Tuur Stuyck.
\newblock Diffavatar: Simulation-ready garment optimization with differentiable simulation.
\newblock In \emph{2024 IEEE/CVF Conference on Computer Vision and Pattern Recognition (CVPR)}, pages 4368--4378. IEEE, 2024.

\bibitem[Loper et~al.(2015)Loper, Mahmood, Romero, Pons-Moll, and Black]{loper2015smpl}
Matthew Loper, Naureen Mahmood, Javier Romero, Gerard Pons-Moll, and Michael~J Black.
\newblock Smpl: A skinned multi-person linear model.
\newblock \emph{ACM Transactions on Graphics (TOG)}, 2015.

\bibitem[Naik et~al.(2026)Naik, Srivastava, Singh, Raj, Jampani, and Sharma]{naik2026dress}
Shanthika Naik, Astitva Srivastava, Kunwar~Maheep Singh, Amit Raj, Varun Jampani, and Avinash Sharma.
\newblock Dress anyone: A method and dataset for 3d garment retargeting.
\newblock \emph{Computer Graphics Forum}, page e70507, 2026.

\bibitem[Patel et~al.(2020)Patel, Liao, and Pons-Moll]{patel20tailornet}
Chaitanya Patel, Zhouyingcheng Liao, and Gerard Pons-Moll.
\newblock Tailornet: Predicting clothing in 3d as a function of human pose, shape and garment style.
\newblock In \emph{{IEEE} Conference on Computer Vision and Pattern Recognition (CVPR)}. {IEEE}, 2020.

\bibitem[Pons-Moll et~al.(2017)Pons-Moll, Pujades, Hu, and Black]{pons2017clothcap}
Gerard Pons-Moll, Sergi Pujades, Sonny Hu, and Michael~J Black.
\newblock Clothcap: Seamless 4d clothing capture and retargeting.
\newblock \emph{ACM Transactions on Graphics (ToG)}, 36\penalty0 (4):\penalty0 1--15, 2017.

\bibitem[Santesteban et~al.(2021)Santesteban, Thuerey, Otaduy, and Casas]{santesteban2021garmentcollisions}
Igor Santesteban, Nils Thuerey, Miguel~A Otaduy, and Dan Casas.
\newblock {Self-Supervised Collision Handling via Generative 3D Garment Models for Virtual Try-On}.
\newblock \emph{IEEE/CVF Conference on Computer Vision and Pattern Recognition (CVPR)}, 2021.

\bibitem[Santesteban et~al.(2022)Santesteban, Otaduy, and Casas]{santesteban2022snug}
Igor Santesteban, Miguel~A Otaduy, and Dan Casas.
\newblock Snug: Self-supervised neural dynamic garments.
\newblock In \emph{2022 IEEE/CVF Conference on Computer Vision and Pattern Recognition (CVPR)}, pages 8130--8140. IEEE, 2022.

\bibitem[Wang(2018)]{wang2018rule}
Huamin Wang.
\newblock Rule-free sewing pattern adjustment with precision and efficiency.
\newblock \emph{ACM Transactions on Graphics (TOG)}, 37\penalty0 (4):\penalty0 1--13, 2018.

\bibitem[Zhang et~al.(2026)Zhang, Xin, Guo, Kang, Chu, and Hu]{zhang2026lobofit}
Meng Zhang, Yu Xin, Feiya Guo, Kaizhang Kang, Mengyu Chu, and Ruizhen Hu.
\newblock Lobofit: Flexible garment refitting via local bone mapping blending.
\newblock In \emph{Proceedings of the Special Interest Group on Computer Graphics and Interactive Techniques Conference Conference Papers}. Association for Computing Machinery, 2026.

\end{thebibliography}
}

\clearpage
\setcounter{page}{1}
\maketitlesupplementary
\setcounter{section}{0}
\renewcommand{\thesection}{\Alph{section}}
\begin{bibunit}[ieeenat_fullname]
\makeatletter
\let\Hy@backout\@gobble
\makeatother

\section{More Results}
\begin{figure*}[t]
  \centering
  \includegraphics[width=0.95\linewidth]{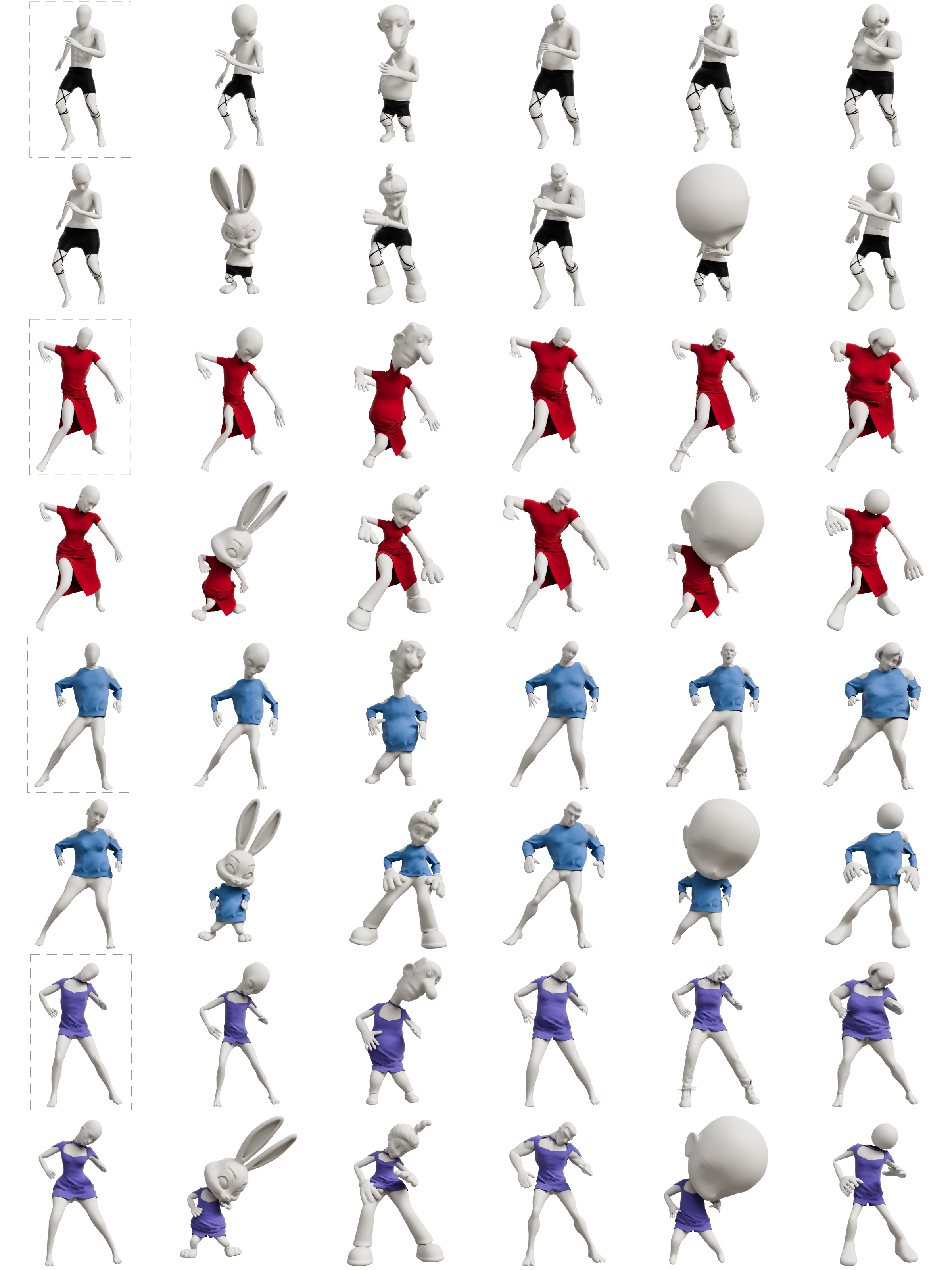}
  \caption{\textbf{More results.} Source inputs are in gray boxes.
}
  \label{fig:more}
\end{figure*}

\begin{figure*}[t]
  \centering
  \includegraphics[width=0.95\linewidth]{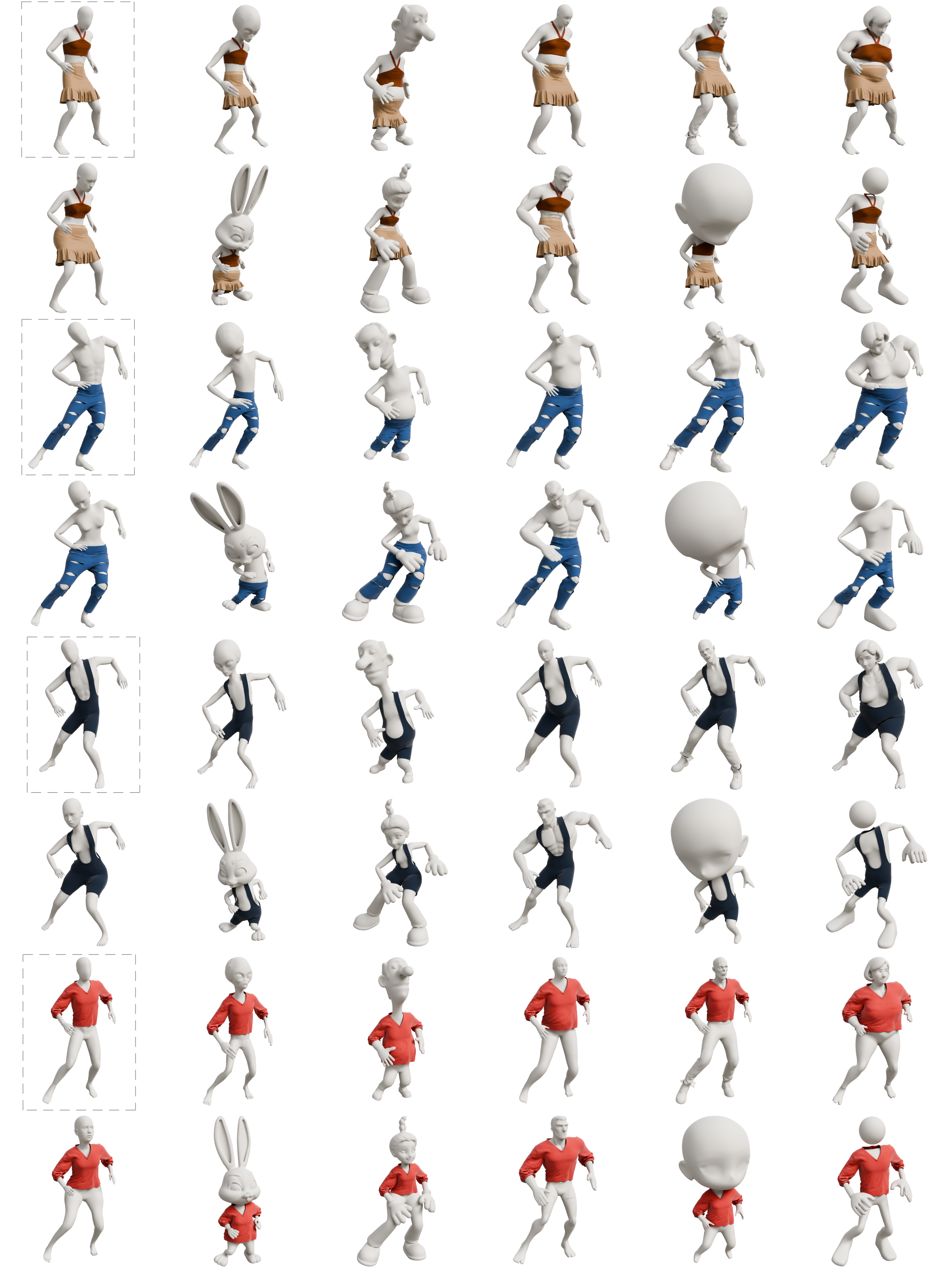}
  \caption{\textbf{More results.} Source inputs are in gray boxes.
}
  \label{fig:more_1}
\end{figure*}

Here we show more results in \cref{fig:more} and \cref{fig:more_1}. None of the bodies, poses or garments appear in the training data. These results demonstrate that our method generalizes well to unseen configurations, producing high-quality refittings while preserving the original garment designs.

\begin{figure}[ht]
  \centering
  \includegraphics[width=\linewidth]{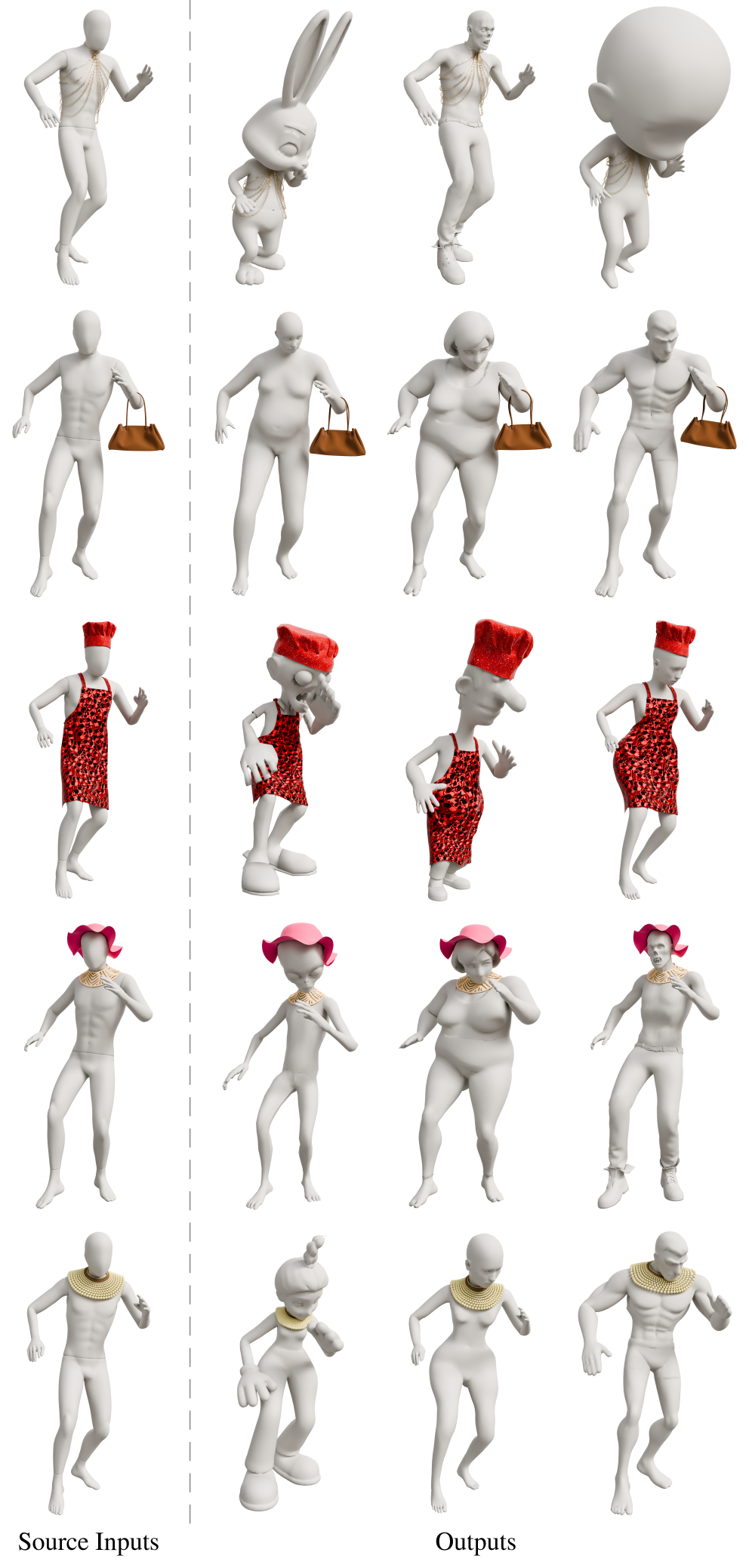}
  \caption{\textbf{Accessory refitting.} Examples of refitting accessories to target characters with different body shapes.}
  \vspace{-5mm}
  \label{fig:accessories}
\end{figure}

\paragraph{Accessories.}
Our method also supports refitting accessories containing both deformable and rigid components (\cref{fig:accessories}). Cloth accessories, such as hats, collars and aprons, can be directly refitted using our method. For mixed-material accessories, we use material labels to identify and refit the deformable components, then reposition the rigid parts according to their attachments. For chains and bead necklaces, we first refit the thin fabric carrier supporting the links or beads, then reposition each rigid piece by estimating its transformation from the nearby carrier vertices before and after refitting. For handbags, we refit the leather handles around the forearm while treating the bag body as rigid. Its rotation is determined by the motion of the handle attachment points, while its translation follows the displacement of the handle segments resting on the forearm. These examples demonstrate the applicability of our method beyond garments to a wider range of character assets, such as jewelry, bags, and headwear, which
are common in character-dressing pipelines.

\begin{figure}[htbp]
  \centering
  \includegraphics[width=1.0\columnwidth]{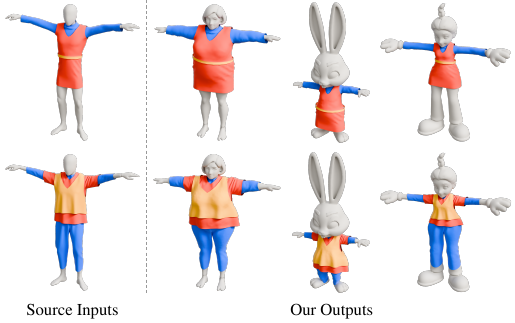}
  \caption{\textbf{Multi-layer garment refitting.} Examples of refitting multi-layer garments to target characters with different shapes.}
  \vspace{-5mm}
  \label{fig:multilayer}
\end{figure}

\paragraph{Multi-layer garments.}
As shown in \cref{fig:multilayer}, our method can also handle multi-layer garments. We refit the layers sequentially from inner to outer, treating the already-refitted inner layers as part of the body. Refitting the dress set (first row, 7867 vertices) takes 3.00 seconds on average, while the bodysuit set (second row, 52295 vertices) takes 7.65 seconds.

\clearpage

\twocolumn[{%
  \centering
  \includegraphics[width=\textwidth]{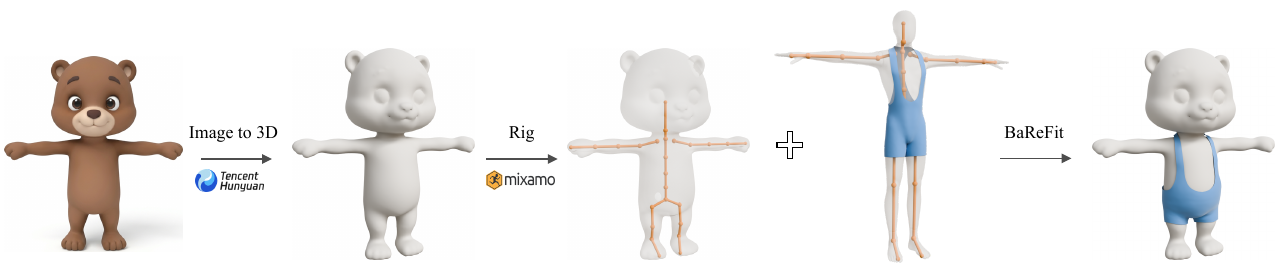}
  \captionof{figure}{\textbf{Dressing a generated character.} A cartoon bear image is converted to a 3D character with
Hunyuan3D~\cite{hunyuan3d2025hunyuan3d} and rigged with Mixamo~\cite{mixamo}, our method then refits the bib shorts from
the source body to the bear.}
  \label{fig:bear_pipeline}
  \vspace{1em}
}]

\begin{figure}[hpbt]
  \centering
  \includegraphics[width=\linewidth]{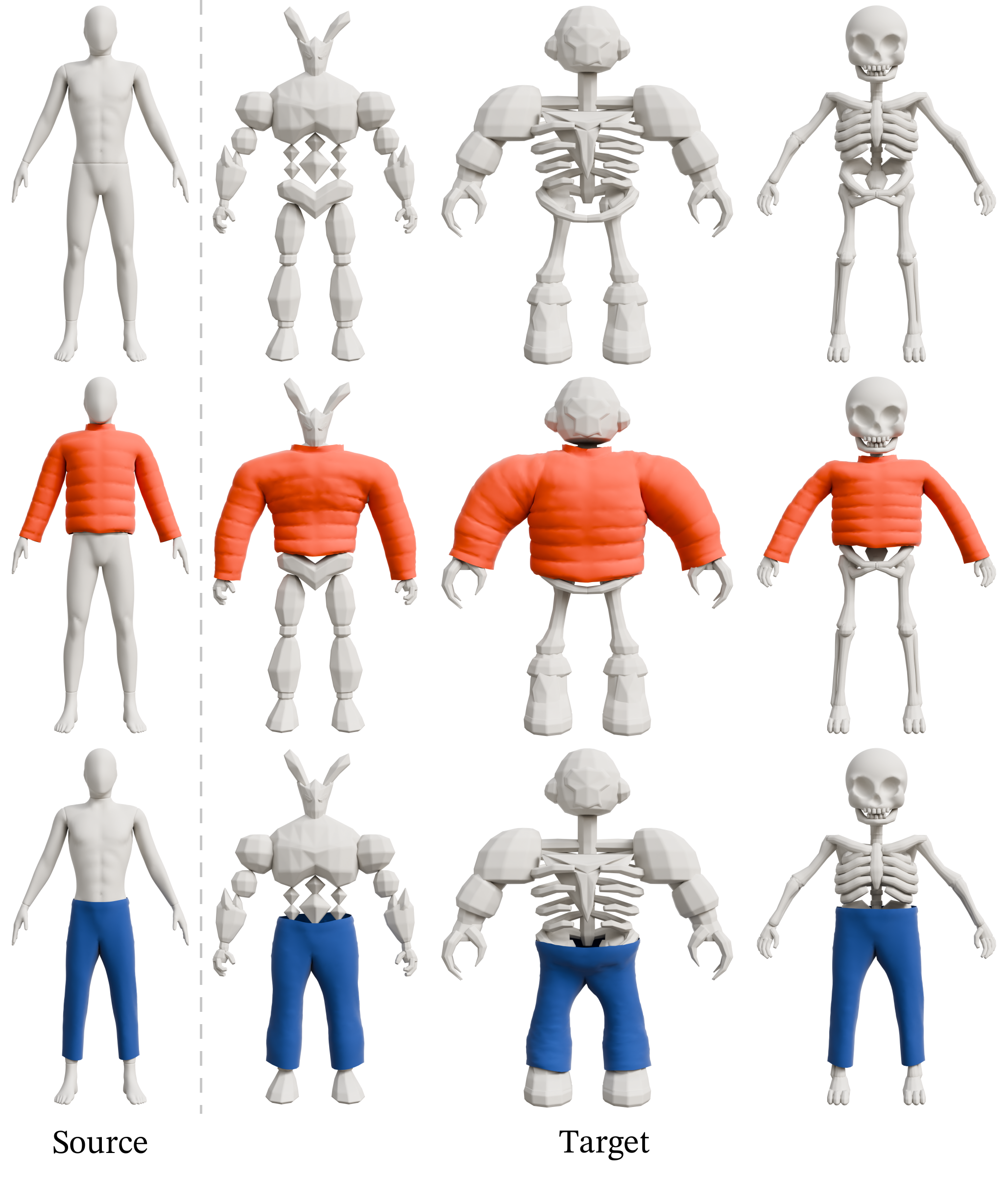}
  \caption{
\textbf{Refitting to characters with open body surfaces.} Left: the source garments on a source body. Right: our results on a rabbit-like golem, an armored skeleton, and a bare skeleton. 
}

  \label{fig:open_surface}
\end{figure}

\paragraph{Characters with open anatomy.}
Our method is not limited to bodies with closed, realistic surfaces. Stylized characters in games and animation often have open body surfaces, armor, or no flesh at all. By simply building per-bone convex hulls with the Trimesh~\cite{trimesh} library, our method handles these bodies as well. As shown in \cref{fig:open_surface}, we refit a puffer jacket and a pair of pants from the source body to a rabbit-like golem, an armored skeleton, and a bare skeleton. The garments adapt to each character's proportions while retaining their details.

\paragraph{Applications.}
Our method refits garments in seconds without per-pair optimization, making it practical to fit a single design to many body shapes. In games and virtual worlds, it could update a player's outfit after a body-shape edit. In digital fashion, designers could preview a garment across a range of body types. Animation teams could use the same workflow to dress a crowd from an existing wardrobe.

In \cref{fig:bear_pipeline}, we show that our method enables garments designed for a normal body to be reused on characters produced by 3D generative models. We generate a 3D character from a single image of a cartoon bear using Hunyuan3D~\cite{hunyuan3d2025hunyuan3d}, rig it with Mixamo~\cite{mixamo}, and refit a pair of bib shorts from the human body to the bear. The bear's large head, short legs, and round belly give it a silhouette quite different from the human body's. The refitted shorts follow the bear's shape while preserving the straps, neckline, and hems of the original design.

\section{Runtime Breakdown}
All inference runtimes are measured on an RTX 6000 Ada GPU (including LoBoFit~\cite{zhang2026lobofit} and IFGR~\cite{huang2025ifgr}). Our method takes 6.27~s per garment on average (5 passes), of which 3.22~s is spent on initialization and 3.05~s on refinement. In the initialization, approximating both the source and target bodies takes 1.69~s; computing the twist-aligned bone frames and the body-aware transfer takes 0.07~s and 0.06~s, and linear blend skinning takes 0.50~s; system overhead takes 0.90~s. In the refinement, preparing the network input takes 2.05~s, while the network prediction takes 0.71~s for all five passes (about 0.14~s per pass); loading the network and writing the result take another 0.29~s. In our timing, both bodies are approximated anew for every garment. When many garments are refitted to the same body, the approximation of that body could be computed once and reused to save time.

\section{Study on Body-Aware Initialization}
\begin{table}[t]
\centering
\caption{\textbf{Ablation of body-aware initialization.} We compare our full initialization with LoBoFit's initialization and four variants, each omitting one component. All geometric losses are reported in units of $10^{-3}$.}
\label{tab:init_ablation}
\setlength{\tabcolsep}{4pt}
\begin{tabular*}{\linewidth}{@{}l@{\extracolsep{\fill}}rrrrr@{}}
\toprule
Initialization & $\mathcal{L}_\text{col}$ & $\mathcal{L}_\text{fit}$ &
$\mathcal{L}_\text{bend}$ & $\mathcal{L}_\text{cur}$ & $\mathcal{L}_\text{lap}$ \\
\midrule
LoBoFit~\cite{zhang2026lobofit} & 110 & 98.5 & 48.3 & 34.5 & 179 \\
\midrule
\textbf{Ours (full)}            & 31.7 & 26.0 & 2.86 & 2.17  & 15.5 \\
\enspace w/o twist alignment   & 38.5 & 30.7 & 6.26 & 3.42  & 44.7 \\
\enspace w/o cylinder scaling  & 105  & 94.0 & 1.31 & 0.169 & 6.51 \\
\enspace w/o diffused weights   & 31.4 & 26.1 & 6.40 & 3.74  & 28.9 \\
\enspace w/o weight smoothing  & 31.2 & 25.8 & 8.24 & 6.98  & 40.6 \\
\bottomrule
\end{tabular*}
\end{table}
To evaluate our body-aware initialization, we compare it with LoBoFit's initialization and four variants that each remove one component. We use the geometric energy losses evaluated immediately after initialization as metrics. As shown in \cref{tab:init_ablation}, our full initialization substantially reduces all losses compared with LoBoFit, providing a better starting point for subsequent refinement.

The ablation results reveal complementary roles of the individual components. Cylinder scaling is crucial for adapting the garment to the target body: without it, collision and fit losses increase to levels comparable to LoBoFit. In contrast, twist alignment, diffused weights, and weight smoothing primarily improve deformation smoothness and geometric preservation. Removing any of them increases bending, curvature, and Laplacian losses, while maintaining relatively low collision and fit losses. Together, these components enable our initialization to achieve both accurate body conformity and high geometric fidelity.


\section{Study on Fit Conditioning}
To evaluate fit preservation, we measure the clearance deviation $|d^t(\mathbf{x}_i)-d^s(\mathbf{x}_i^s)|$ over all masked vertices ($m_i=1$) and average it over the test set. Our body-aware initialization yields a fit error of 9.72\,mm. Feed-forward refinement reduces it to 3.61\,mm after three passes and 3.47\,mm after five, both below the 4.02\,mm achieved by LoBoFit's per-instance optimization.

\begin{table}[t]
\centering
\caption{Ablation of the fit-mask input.
Binary mask $m_i$ replaces the fit feature $f_i$ input with a binary per-vertex flag that marks the fit-mask vertices.
Losses are in units of $10^{-3}$.
Both learned models use 5 refinement passes.}
\label{tab:abl_fitflag}
\resizebox{\linewidth}{!}{%
\begin{tabular}{lcccccccc}
\toprule
 & $\mathcal{L}_\text{col}$ & $\mathcal{L}_\text{fit}$ & $\mathcal{L}_\text{bend}$ & $\mathcal{L}_\text{cur}$ & $\mathcal{L}_\text{lap}$ & $\mathcal{L}_\text{ax}$ & Total\\
\midrule
LoBoFit         & \textbf{0.221} & 2.52 & 3.44 & 0.314 & 4.23 & 2.69 & 13.41 \\
Binary fit flag & 0.560 & 7.46 & \textbf{2.24} & 0.369 & 4.18 & \textbf{1.01} & 15.82 \\
Ours            & 0.335 & \textbf{2.26} & 2.95 & \textbf{0.292} & \textbf{3.27} & 1.18 & \textbf{10.28} \\
\bottomrule
\end{tabular}}
\end{table}
We further ablate the fit feature $f_i$ (\cref{eq:fit-feature} of the main paper) by conditioning the network directly on the binary mask $m_i$ instead (\cref{tab:abl_fitflag}).
The mask indicates which vertices should preserve their clearance, but not the explicit distance each one currently deviates from it.
Without this input, $\mathcal{L}_\text{fit}$ rises from 2.26 to 7.46, $\mathcal{L}_\text{col}$ from 0.335 to 0.560, and the total loss from 10.28 to 15.82.
The lower $\mathcal{L}_\text{bend}$ and $\mathcal{L}_\text{ax}$ of this variant do not indicate better quality, as they result from a garment that stays loose instead of following the body shape.
Conditioning on the signed clearance deviation $f_i$ thus provides the per-vertex information required for accurate fit control.

\section{Study on Recurrent Refinement}
\rl{We evaluate the effect of varying the number of refinement passes in \cref{tab:pass_ablation}. Increasing the number of passes reduces collision and fit losses while improving local geometric fidelity, as reflected in lower bending, curvature, and Laplacian losses. Although the axial loss gradually increases, it remains below that of LoBoFit (2.69). Since the improvement in total loss largely saturates after five passes, we use five passes by default to balance refitting quality and computational efficiency.}


\section{Study on Self-Intersection}
\rl{
We evaluate garment self-intersection as the percentage of triangles involved in self-intersections across the full test set. As shown in \cref{tab:self_intersection}, LoBoFit reduces this rate from 1.51\% at initialization to 0.84\% after optimization. In contrast, our initialization already achieves 0.60\%, further decreasing to 0.57\% and 0.56\% after three and five refinement passes, respectively, yielding a 33.3\% lower self-intersection rate than LoBoFit.
\begin{table}[htb]
  \centering
  \caption{\textbf{Garment self-intersection.} Percentage of triangles involved in self-intersections on the full test set. Lower is better.}
  \label{tab:self_intersection}
  \small
  \setlength{\tabcolsep}{5pt}
  \begin{tabular}{ cc ccc}
    \toprule
            \multicolumn{2}{c}{LoBoFit} & \multicolumn{3}{c}{Ours} \\
    \cmidrule(lr){1-2} \cmidrule(lr){3-5}
      Init & Final & Init & 3 passes & 5 passes \\
    \midrule
        1.51 & 0.84  & 0.60 & 0.57     & \textbf{0.56} \\
    \bottomrule
  \end{tabular}
\end{table}


The improvement primarily stems from our body-aware initialization. LoBoFit's bone-local mappings neglect body-thickness variations and frame-roll discrepancies, which can lead to inconsistent vertex transfers around bent joints. Blending these transfers may fold the garment into itself, particularly for loose garments such as skirts that follow the leg bones and fold near the knees. In contrast, our body-aware cylinder scaling and smoothed skinning weights produce more coherent vertex transfers, while twist-aligned bone frames prevent spurious rotations, effectively reducing these artifacts.}

\begin{table*}[htbp]
\centering
\caption{\textbf{Effect of refinement passes.} Parentheses indicate the number of refinement passes at inference. Geometric losses and their sum (Total) are reported in units of $10^{-3}$, while penetration area (Pen. area) is measured in $\mathrm{cm}^2$. Lower is better for all metrics.}
\label{tab:pass_ablation}
\normalsize
\setlength{\tabcolsep}{3.5pt}
\renewcommand{\arraystretch}{1.12}
\begin{tabular*}{\linewidth}{@{\extracolsep{\fill}}l*{8}{c}@{}}
\toprule
 & $\mathcal{L}_{\text{col}}$ & $\mathcal{L}_{\text{fit}}$ & $\mathcal{L}_{\text{bend}}$ & $\mathcal{L}_{\text{cur}}$ & $\mathcal{L}_{\text{lap}}$ & $\mathcal{L}_{\text{ax}}$ & Total & Pen.\ area (cm$^2$) \\
\midrule
LoBoFit                    & \textbf{0.221} & 2.52 & 3.44 & 0.314 & 4.23 & 2.69 & 13.41 & 11.07 \\
\midrule
Ours (1 pass)              & 1.78  & 3.75 & 3.54 & 0.822 & 4.82 & \textbf{0.767} & 15.47 & 67.42 \\
Ours (3 passes)            & 0.405 & 2.49 & 3.05 & 0.362 & 3.38 & 0.996 & 10.69 & 8.08 \\
Ours (5 passes)            & 0.335 & 2.26 & 2.95 & 0.292 & 3.27 & 1.18 & 10.28 & 5.71 \\
Ours (7 passes)            & 0.321 & 2.16 & 2.88 & 0.269 & 3.22 & 1.36 & \textbf{10.21} & 4.98 \\
Ours (9 passes)            & 0.316 & 2.11 & 2.83 & 0.266 & 3.18 & 1.54 & 10.24 & 4.57 \\
Ours (11 passes)           & 0.315 & \textbf{2.08} & \textbf{2.79} & \textbf{0.263} & \textbf{3.15} & 1.72 & 10.32 & \textbf{4.31} \\
\bottomrule
\end{tabular*}
\end{table*}

\section{Body-Aware Initialization Details}
\begin{figure}[t]
  \centering
  \includegraphics[width=\linewidth]{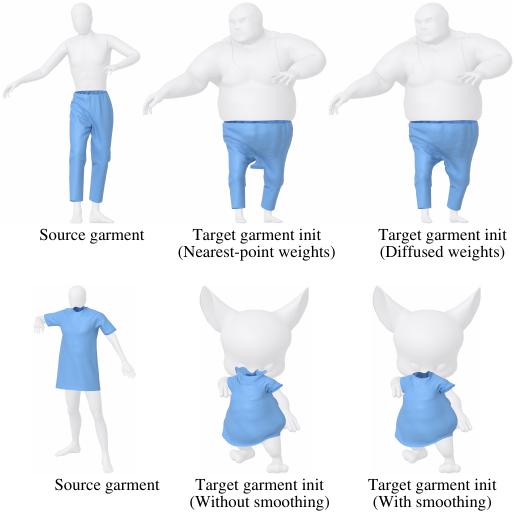}
  \caption{\textbf{Effect of diffused skinning weights and weight smoothing.}
Top: source pants (left) and target initializations using nearest-point weights (middle) and diffused weights (right).
Diffusion removes the flap between the legs and reduces blending artifacts around the crotch and thighs.
Bottom: source T-shirt (left) and target initializations without (middle) and with (right) weight smoothing.
Smoothing removes the stretching at the collar, where the body and head scales are changing very differently from source to target.}
  \label{fig:weights_diffusion_smoothing}
\end{figure}

\rl{
\paragraph{Linear blend skinning.}
The blending in \cref{eq:blend} in the main paper requires skinning weights for each source garment vertex to determine the influence of individual bones. A straightforward nearest-point assignment, which transfers weights from the closest source-body point, can produce abrupt changes in bone influences between neighboring garment vertices, particularly in regions spanning different body parts, such as a skirt between the legs. To alleviate this issue, we adopt the sampling-based diffusion strategy of~\cite{santesteban2021garmentcollisions}. We sample Gaussian offsets around each garment vertex, with the sampling scale proportional to its distance from the source body. The sampled points are then projected onto the source-body surface, and their skinning weights are averaged to obtain the weights for the garment vertex. This produces smoother transitions in bone influences and more coherent blending, especially for loose garments: in
\cref{fig:weights_diffusion_smoothing} (top), the pants initialization shows fewer blending artifacts around the crotch
and thighs.

Although diffusion smooths abrupt changes in skinning weights, blending can still distort garments when neighboring body parts undergo different scale changes. For example, a disproportionately large target head can cause collar stretching as shown in \cref{fig:weights_diffusion_smoothing} (bottom). We therefore further smooth the garment skinning weights, with stronger smoothing where neighboring body parts differ more in scale change. When their scale changes are similar, the weights remain unchanged, preserving the original garment for identical source and target bodies. The resulting weights are used in \cref{eq:blend}.}

\begin{figure}[h]
  \centering
  \includegraphics[width=\linewidth]{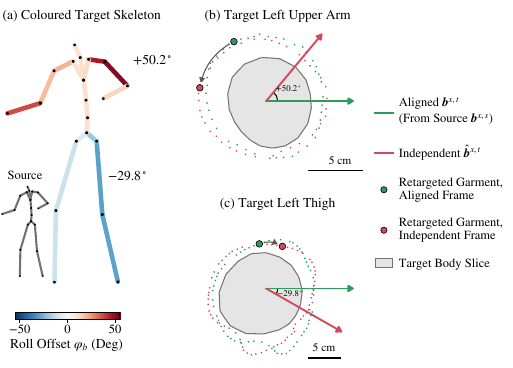}
  \caption{
\textbf{Bone-frame roll mismatch.}
(a) Target skeleton colored by roll offset $\varphi_b$.
(b, c) Cross-sections at $50\%$ of the target left upper arm and
$60\%$ of the target left thigh, viewed from the distal end.
Source garment vertices near the corresponding bone positions are transferred using independent (red) or aligned (green) target bone frames. Gray regions show target-body cross-sections; circled points mark the transferred positions of the same source vertex, and arrows indicate transverse axis directions. Despite differences of less than $2^\circ$ between corresponding bone directions, the frame roll offsets reach $+50.2^\circ$ at the upper arm and $-29.8^\circ$ at the thigh.
}
  \label{fig:frame-alignment}
\end{figure}

\rl{
\paragraph{Twist-aligned bone frames.}
\cref{fig:frame-alignment} compares garment transfers using independently constructed and twist-aligned target bone frames. As each bone's transverse axis is obtained by projecting its parent's transverse axis onto the plane orthogonal to the bone direction, this recursive construction makes the frame roll dependent on upstream joint configurations and sensitive to ill-conditioned projections. Consequently, independently constructed source and target frames may exhibit substantial roll discrepancies even when corresponding bone directions are nearly identical, as shown by the red points in \cref{fig:frame-alignment}. In contrast, our twist-aligned frames avoid these rotations and produce more consistent garment placement, as shown by the green points.
}


\section{Residual Refiner Details}
\label{sec:refiner-details}

\paragraph{Network architecture.}
The refiner $\mathcal{R}_\theta$ follows the encode-process-decode design of HOOD~\cite{grigorev2023hood}.
Its graph has two node types: garment vertices and target-body vertices.
Garment vertices are connected by the mesh edges and by the edges of three coarser levels obtained by graph coarsening of the garment mesh.
Each garment vertex is also connected to its nearest target-body vertex within a radius $\rho$.

We use a processor with 18 message-passing blocks arranged in a U-shape.
The processor passes messages first on the full mesh $\ell_0$, then on coarser and coarser levels down to $\ell_3$, and then back up to the full mesh.
On the way down, each vertex gathers information from a wider part of the garment.
On the way back up, this information returns to every vertex of the full mesh, where the local detail is kept.
In every step, garment vertices also exchange messages with the target body.
Separate MLPs encode each node and edge type, with one edge encoder per level.
A vertex MLP decodes the final garment latents into the displacement $\Delta\mathbf{X}^{(k)}$.

\paragraph{Inputs.}
Before input to the network, each body is centered at the center of its bounding box and scaled so that the longest side of the box is one.
The source garment is normalized with the source body, and the current garment with the target body.

Each garment vertex is connected to its nearest target-body vertex if that vertex lies within $\rho=6$\,cm on the original body. Only body vertices that receive such an edge enter the graph.

Unmasked vertices receive the constant $\bar{f}=-2$, corresponding to approximately twice the body height in magnitude and lying far outside the range of actual clearance deviations. This allows the network to distinguish masked from unmasked vertices.

\paragraph{Fit masks.}
Following LoBoFit~\cite{zhang2026lobofit}, masks are unions of body regions restricted to garment vertices close to the source body. Torso, arm, and leg regions contain vertices whose skinning weights on the corresponding bones sum to at least one half. The waistband region contains vertices between the hip and spine joints. Dataset masks select these regions according to garment type.

During self-supervised training, we generate random fit masks by selecting the torso, waistband and each pair of limbs independently. At inference, users can specify masked vertices either by body region or manually.

\section{Training Data Generation}
\label{sec:training_data}

The training assets (including single-layer garments and target bodies) are from LoBoFit~\cite{zhang2026lobofit}. We generate the ground-truth garments $\mathbf{X}^t_{\mathrm{gt}}$ used in $\mathcal{L}_{\mathrm{S}}$ by refining our
initialization with LoBoFit's coarse-to-fine optimization~\cite{zhang2026lobofit}, keeping its refitting energy and
optimizer settings. LoBoFit first optimizes a simplified garment mesh and then starts the full-resolution stage from the
coarse result upsampled to the fine mesh. This upsampling replaces the fine garment by an interpolation of the coarse one,
which would discard the fine-scale geometry of our initialization.

We therefore compute our initialization at both resolutions, obtaining $\hat{\mathbf{X}}^t_c$ on the coarse mesh and
$\hat{\mathbf{X}}^t$ on the fine mesh. The coarse stage starts from $\hat{\mathbf{X}}^t_c$ and yields
$\mathbf{X}^t_{\mathrm{gt},c}$, of which we pass only the displacement to the fine mesh:
\begin{equation}
  \mathbf{X}^t_0=\hat{\mathbf{X}}^t+\mathcal{U}\bigl(\mathbf{X}^t_{\mathrm{gt},c}-\hat{\mathbf{X}}^t_c\bigr),
  \label{eq:handoff}
\end{equation}
where $\mathcal{U}$ is the barycentric coarse-to-fine map. The coarse stage thus contributes the large-scale
correction, while the fine stage starts from the fine-scale detail of our initialization and produces
$\mathbf{X}^t_{\mathrm{gt}}$. Both stages run for a fixed number of iterations (6000 coarse, 4000 fine). Compared with LoBoFit's own pipeline, this lowers the final refitting energy from $10.12$ to $5.30$ ($\times10^{-3}$), averaged over 200 random refitting pairs from the training set, mainly by keeping fine-scale details such as wrinkles and gathers, and thus provides better training data.





\section{Training Details}
\paragraph{Refitting energy.}
We adopt the refitting loss terms from LoBoFit~\cite{zhang2026lobofit}. The signed distance functions $d^s$ and $d^t$ in \cref{eq:fit-feature} measure the shortest distances to the source and target body surfaces, respectively, with negative values inside the bodies.
Let $A_i$ be the area of the target-body face containing the closest point to $\mathbf{x}_i$, where $\mathbf{x}_i$ is a vertex of the refitted garment $\mathbf{X}^t$.
The collision and fit terms are
\begin{align}
  \mathcal{L}_{\mathrm{col}} &= \frac{\sum_i A_i\max\!\big(0,\epsilon-d^t(\mathbf{x}_i)\big)}{\sum_i A_i},\\
  \mathcal{L}_{\mathrm{fit}} &= \sum_{i:\,m_i=1} A_i\big(d^t(\mathbf{x}_i)-d^s(\mathbf{x}_i^s)\big)^2,
\end{align}
with margin $\epsilon=8$\,mm.
The fit term preserves the original garment-to-body clearance at masked vertices, which are restricted to those within $2$\,cm of the source body ($d^s(\mathbf{x}_i^s)<2$\,cm).
The bending and curvature terms are
\begin{align}
  \mathcal{L}_{\mathrm{bend}} &= \sum_e\ell_e(\theta_e-\theta_e^s)^2,\\
  \mathcal{L}_{\mathrm{cur}} &= \sum_{(e,e')}\ell_{ee'}(\cos\gamma_{ee'}-\cos\gamma_{ee'}^s)^2,
\end{align}
where $\theta_e$ is the angle between the normals of the two faces at interior edge $e$, and $\gamma_{ee'}$ the angle between consecutive edges $e,e'$ of a boundary loop.
The weight $\ell_e$ is the source length of $e$ divided by the total source edge length, and $\ell_{ee'}$ the summed source length of $e$ and $e'$, divided by its sum over the loop.
With the cotangent Laplacian $\mathbf{L}$ of the source garment, the detail term $\mathcal{L}_{\mathrm{lap}}$ is defined as
\begin{equation}
\mathcal{L}_{\mathrm{lap}}=\left\|\frac{\mathbf{L}\mathbf{X}^t}{\|\mathbf{L}\mathbf{X}^t\|}-\frac{\mathbf{L}\mathbf{X}^s}{\|\mathbf{L}\mathbf{X}^s\|}\right\|^2,
\end{equation}
where the normalization removes uniform scaling.
For training, we compute the terms in the body-normalized frame with our own weights.
On masked vertices, we lower the collision margin to $\min\!\big(\epsilon,\max(0,d^s(\mathbf{x}_i^s))\big)$, so that the collision term does not push a vertex looser than its fit target.
\paragraph{Training.}
We train the refiner on three NVIDIA RTX 6000 Ada GPUs, with one sample per GPU. Training proceeds in three stages. The supervised and mixed stages each run for 50k iterations at a learning rate of $2\times10^{-4}$, with the mixed stage combining $\mathcal{L}_{\mathrm{S}}$ and $\mathcal{L}_{\mathrm{E}}$. The final self-supervised stage runs for 160k iterations, with the learning rate decaying from $8\times10^{-5}$ to $5\times10^{-6}$. Each iteration unrolls two refinement passes, increased to three during self-supervised training.

During self-supervised training, we replace the dataset fit mask with a random mask in 50\% of the iterations.
Each random mask independently includes the torso, waistband, and each pair of arms and legs, each with a probability of 0.5. 
To make the refiner robust to initialization errors, we also perturb the initialization for half of the training samples.
Specifically, we enlarge or shrink the fitted ellipses of the target body by a random offset: one offset, drawn uniformly between $-5$ and $15$\,mm, is shared by all bones, and a small per-bone offset with a standard deviation of $4$\,mm is added to it. This moves garment regions closer to or farther from the body while preserving their wrinkles. We precompute four perturbed initializations per training pair.

The weights of the six terms in $\mathcal{L}_{\mathrm{E}}$ (collision, fit, bending, curvature, Laplacian and axial) are initially set to $(10,100,1,1,0.5,0.1)$ during the mixed stage and the first 75k self-supervised iterations. We then double the collision and fit weights to $(20, 200, 1, 1, 0.5, 0.1)$ for the subsequent 85k iterations.

\begin{figure}[hpbt]
  \centering
  \includegraphics[width=\linewidth]{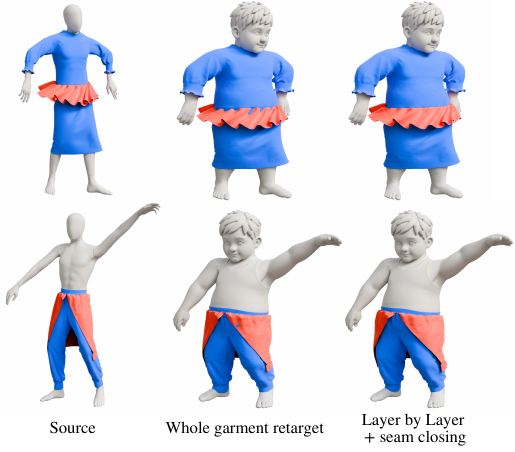}
  \caption{\textbf{Refitting non-manifold garments.} Left to right: the source garment, the result of refitting the whole
garment at once, and the result of refitting its layers separately and closing the seams.
}
  \label{fig:seam_layer}
\end{figure}

\section{Limitations}
Our method has several limitations. First, it cannot directly handle garments with non-manifold connections, such as a skirt with attached ruffles, since the refiner does not model contact between overlapping garment parts. However, such garments can still be refitted by separating them along non-manifold edges, refitting the resulting parts separately, and closing the seam gaps through a short post-optimization (about 0.5 s). As shown in \cref{fig:seam_layer}, this strategy effectively avoids the self-intersections caused by refitting the entire garment at once. Second, our method preserves the geometric details of the source garment, which may not remain physically plausible on the target body. Third, some body penetrations remain. However, unlike LoBoFit, which can leave garments deeply embedded in the body, our residual penetrations are primarily concentrated around regions of body self-intersection, such as the armpits, where closely conforming garments may intersect the overlapping body surfaces. 

{
    \small
    \def\backref#1{}\def\backrefalt#1#2#3#4{}%
    \putbib[main]
}
\end{bibunit}

\end{document}